\pdfoutput=1
\documentclass[11pt]{article}

\newif\ifanonymous
\anonymousfalse

\usepackage[margin=1in]{geometry}
\usepackage[utf8]{inputenc}
\usepackage[T1]{fontenc}
\usepackage{lmodern}
\usepackage{microtype}
\usepackage{amsmath,amssymb,amsthm}
\usepackage{booktabs}
\usepackage{graphicx}
\graphicspath{{figures/}}
\usepackage{subcaption}
\usepackage{xcolor}
\usepackage[round]{natbib}
\usepackage[colorlinks=true,linkcolor=blue!60!black,citecolor=blue!60!black,urlcolor=blue!60!black]{hyperref}
\usepackage[capitalize,noabbrev]{cleveref}

\newcommand{\vjepa}{V-JEPA~2}
\newcommand{\poolsal}{\texttt{sal}}
\newcommand{\pooltmean}{\texttt{tmean}}
\newcommand{\poolobj}{\texttt{obj}}

\newcommand{\dir}{\theta}
\newcommand{\spd}{v}
\newcommand{\acc}{a}

\newcommand{\dxlin}{\Delta x_{\mathrm{lin}}}

\newcommand{\R}{\mathbb{R}}
\newcommand{\norm}[1]{\left\lVert #1 \right\rVert_2}

\title{Topology Governs Steerability: Geometry and Causal Control of Physical Variables in V-JEPA~2}

\ifanonymous
  \author{Anonymous Authors}
\else
  \author{
    \begin{tabular}{c@{\qquad\qquad}c}
      Vishal Das & Vivek Khetan \\
      \texttt{\small vishaldas@alumni.stanford.edu} & \texttt{\small vivek.khetan@utexas.edu}
    \end{tabular} \\[8pt]
    Independent Research
  }
\fi

\date{}

\begin{document}
\maketitle

\begin{abstract}
Video world models learn rich motion representations, yet linear decodability does not guarantee causal control.
We study a frozen \vjepa{} encoder on a simplified synthetic testbed ($16$-frame single-disk videos) to isolate how representation geometry governs steering across direction, speed, and acceleration.
Under leak-free salience pooling and held-out-value evaluation, all three variables are strongly linearly decodable and, contrary to prior claims, comparably redundant ($67$--$71$ rounds of linear probe erasure before $R^2$ halves).
Instead, \emph{topology} separates them: speed and acceleration lie on open curves, whereas direction forms a closed ring separating motion axis from travel direction.
This ring exposes two linear steering failures.
First, straight-line edits stray off the representation curve for all three variables, yet break only for direction in our tests.
Straight paths across the ring cut through its hollow center ($0/1{,}148$ clips), creating ``ghost states'' where motion axis and speed survive while direction collapses.
Second, even when linear steering jumps directly to a valid direction at layer~$16$, downstream encoder attention rotates it away ($77\%$ of decay), leaving only $25\%$ of the shift four blocks later.
In contrast, a single on-manifold edit targeting a periodic spline keeps $76\%$ after four blocks ($3.6\times$ linear steering at matched size) and beats four-layer linear clamping at similar cost.
Most importantly, it redirects \vjepa{}'s $12$-layer latent predictor onto the target direction ($89\%$ of achievable gain vs.\ $6.6\%$ for linear steering, or $38\%$ at matched size).
While margins may shift in complex natural video, satisfying a linear probe is not the same as steering a world model.

\end{abstract}

\section{Introduction}
\label{sec:intro}

Self-supervised video world models such as \vjepa{}~\citep{bardes2024vjepa,assran2025vjepa2} learn to predict future representations directly in latent space rather than pixel space.
Recent probing studies show that basic physical quantities (including object speed, acceleration, and motion direction) are linearly decodable from their frozen residual stream~\citep{joseph2026interpreting}.
Yet linear decodability only tells us what an external observer can \emph{read} from an activation, not how the model \emph{computes} with that information or whether we can causally \emph{steer} its predictions.
Indeed, we show that a linear intervention can satisfy every probe pointed at the edited layer while leaving the world model's forecast of the future almost untouched.
Our central claim in this controlled setting is simple: \emph{satisfying a linear probe is not the same as steering a world model, and our evidence suggests that whether straight-line interpolation breaks is driven primarily by representation topology rather than curvature alone.}

\begin{figure}[t]
\centering
\includegraphics[width=0.98\linewidth]{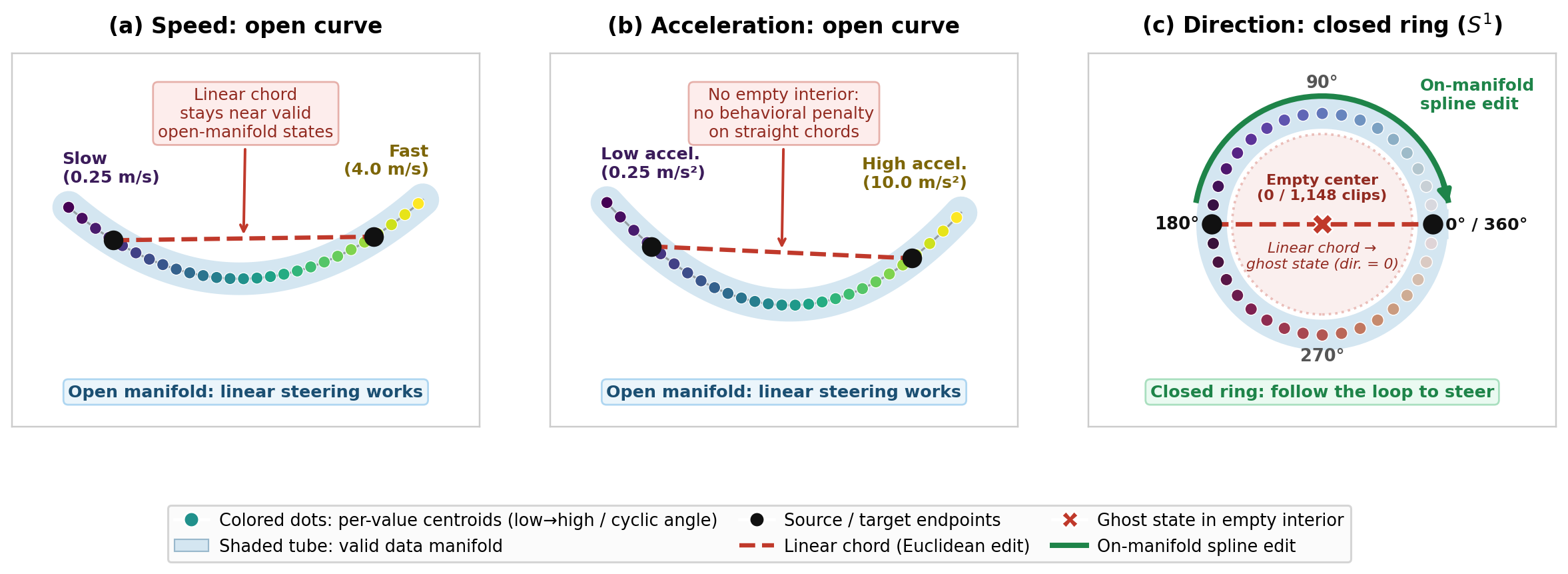}
\caption{Conceptual overview of how representation topology shapes steerability in our \vjepa{} testbed (see \cref{fig:manifold_dir}, \cref{fig:app_manifold_speed}, and \cref{fig:app_manifold_acceleration} for the measured PCA centroids). \textbf{(a)}~Speed and \textbf{(b)}~acceleration trace open curves with no unoccupied interior, where straight-line chords remain near valid open-manifold states and incur no observed behavioral penalty. \textbf{(c)}~Motion direction wraps periodically around a closed ring ($S^1$) enclosing an empty center ($0/1{,}148$ training clips): straight-line chords cut across the hollow center into a zero-direction ghost state, whereas periodic-spline steering stays on the loop during interpolation and, as a single on-manifold edit to the target angle, redirects \vjepa{}'s latent forecast.}
\label{fig:overview}
\end{figure}

Testing when linear control succeeds or fails requires comparing variables with different intrinsic geometries inside the same frozen model, alongside a real downstream behavioral channel.
Frozen \vjepa{} ViT-L/16-256 evaluated on simplified 2D synthetic motion videos (a single high-contrast disk moving across an empty background) provides a clean laboratory for uncovering these fundamentals without visual clutter.
First, it pairs two open-manifold scalar quantities, speed ($\spd$) and acceleration ($\acc$), with a closed-manifold cyclic variable, motion direction ($\dir \in [0^\circ, 360^\circ)$), allowing direct head-to-head controls across all $26$ residual-stream states (\cref{fig:overview}).
Second, we pair this testbed with strict methodological controls: leak-free top-$8$ salience pooling (\poolsal{}) to avoid both uniform-mean spatial dilution (\pooltmean{}) and trajectory-mask label leakage (\poolobj{}, bounded by a tracker-only oracle), together with strictly interior held-out-\emph{value} splits that test continuous interpolation rather than clip memorization.
Third, the \vjepa{} checkpoint ships a driveable $12$-layer latent predictor, enabling us to measure whether an encoder intervention actually redirects the model's own future latent forecast rather than merely moving a downstream probe.

Our analysis unfolds in three parts, sharpening prior probing claims about physical variables in \vjepa{}~\citep{joseph2026interpreting} and building directly on the spline-based manifold steering framework of \citet{wurgaft2026manifold}, who demonstrated shared representation--behavior geometry in both LLMs and a physical-dynamics video world model.
First, we map how frozen \vjepa{} represents all three variables (\cref{sec:representations}).
All three are strongly linearly decodable and, contrary to prior claims that direction is uniquely high-dimensional, comparably redundant across ${\sim}70$ rounds of linear probe erasure~\citep{ravfogel2020null}; direction's apparent $2\times$ dimension count largely reflects rank-$2$ $(\sin\dir, \cos\dir)$ readout accounting.
What actually separates direction from speed and acceleration is \emph{topology}: speed and acceleration lie on smooth open curves, whereas direction forms a closed $2$--$4$D ring carrying a network-generated Fourier ladder ($m \in \{1, 2, 4\}$)~\citep{nanda2023progress,engels2025not} that separates motion direction ($m=1$) from an emergent $180^\circ$-invariant motion-axis code ($m=2, 4$).

Second, we diagnose two distinct ways linear steering fails on this closed ring (\cref{sec:steering_geometry}).
Moving in a straight line between activations strays $80$--$117\times$ farther off the representation curve than curved paths for \emph{all three} variables, yet we observe behavioral breakdown for direction while finding no comparable penalty for open-manifold speed or acceleration.
Because 2D motion direction wraps periodically around a closed ring ($S^1$), straight chords cut through its hollow center ($0$ of $1{,}148$ training clips inside) into unoccupied ``ghost states'' where motion axis and speed remain encoded while direction collapses to zero information.
Even when multi-probe linear steering~\citep{joseph2026interpreting,turner2023activation} avoids that empty interior by jumping directly to a valid direction at layer~$16$, enlarging the steering subspace destroys cross-variable specificity, and downstream encoder \emph{attention rotates} the edit out of the direction subspace (accounting for $77\%$ of decay, with MLP effects secondary and LayerNorm rescaling negligible).

Third, we show that geometry-respecting control reverses these failures (\cref{sec:manifold_control}).
Replacing ambient-space linear edits (minimum-norm steps in the $1024$-D residual stream, added uniformly across tokens at layer~$16$) with a single on-manifold edit using the $64$-D PCA centroid-spline method of \citet{wurgaft2026manifold}, adapted with a periodic boundary condition for 2D planar motion, flips the static ranking measured at layer~$16$.
Although multi-probe linear steering wins statically at the edited layer, four blocks downstream the single spline edit retains $3.6\times$ more alignment at matched edit size, outperforms four layers of continuous linear clamping~\citep{templeton2024scaling} at similar total perturbation cost, and redirects \vjepa{}'s own $12$-layer latent predictor onto the target direction where linear steering barely moves the forecast.

\paragraph{Scope and assumptions.}
Our goal is to uncover fundamental geometric mechanisms in a clean, controllable laboratory rather than to claim that every quantitative outcome holds unchanged across all video domains.
All empirical findings below rest on four explicit assumptions: (i)~stimuli consist of a single high-contrast moving disk on an empty background, omitting multi-object interactions, occlusion, and background clutter; (ii)~speed and acceleration are varied in mutually exclusive primary datasets (no clip has both non-zero); (iii)~we feed native $16$-frame clips to an encoder pretrained at $64$ frames (\texttt{fpc64}); and (iv)~behavioral evaluation probes \vjepa{}'s \emph{latent} predictor forecasts rather than pixel-decoded video rollouts.
In richer natural-video or multi-object scenes, exact emergence depths, single-probe efficacy, and steering margins may shift (indeed, we already observe earlier direction emergence here than in cluttered scenes~\citep{joseph2026interpreting}), and we discuss concrete ablations for complex regimes in \cref{sec:discussion}.

Within this controlled setting, we make four contributions:
\begin{enumerate}
    \item \textbf{Methodological controls and harmonic ring geometry (\cref{sec:setup,sec:representations}).} We isolate spatial pooling dilution (\pooltmean{} vs.\ \poolsal{}), trajectory-mask leakage (\poolobj{} vs.\ a tracker-only oracle), and readout-rank accounting; in frozen \vjepa{}, we find comparable ${\sim}70$-readout redundancy across all three physical variables and uncover an emergent $m \in \{1, 2, 4\}$ Fourier ladder dissociating motion direction from motion axis.
    \item \textbf{Topology over curvature and ghost states (\cref{sec:steering_geometry}).} Using matched open-manifold scalar controls and radial-shell occupancy ($0$ of $1{,}148$ training clips inside the center), we provide evidence that off-manifold distance alone is not sufficient for breakdown, and that closed-ring topology can push straight-line paths into unoccupied ghost states.
    \item \textbf{Mechanistic diagnosis of linear edit decay (\cref{sec:steering_geometry}).} Through half-block causal instrumentation, we find that downstream attention accounts for most of the decay of Euclidean edits ($77\%$; $69\%$ norm retained) by rotating them out of the readout subspace, while LayerNorm rescaling is negligible and MLP effects are secondary ($23\%$).
    \item \textbf{Endpoint reversal, clamping benchmark, and latent forecast steering (\cref{sec:manifold_control}).} Applying the centroid-spline steering method of \citet{wurgaft2026manifold} as a single on-manifold edit at layer~$16$, we show that it reverses static endpoint rankings against multi-probe linear steering under propagation ($3.6\times$ norm-matched retention), outperforms four-block feature clamping at comparable edit cost, and redirects \vjepa{}'s predictor latent forecast ($89\%$ vs.\ $6.6\%$ gap closed).
\end{enumerate}

\section{Related Work}
\label{sec:related}

\paragraph{Video world models and physics representations.}
Joint-embedding predictive architectures (JEPAs)~\citep{lecun2022path} learn world models by predicting masked representations directly in an abstract latent space rather than reconstructing unpredictable pixel details, scaling to large-scale video pretraining in V-JEPA~\citep{bardes2024vjepa} and \vjepa{}~\citep{assran2025vjepa2}.
Most closely related to our study, \citet{joseph2026interpreting} probe frozen video world models for physical variables, reporting a mid-depth ``Physics Emergence Zone'' and arguing that motion direction occupies a uniquely high-dimensional circular population code requiring multi-probe steering.
In concurrent workshop work on \vjepa{}, \citet{bouwens2026causal} apply linear subspace ablation and patching to discrete $8$-way motion direction, independently observing early-layer encoding and strong distributed redundancy (termed causal degeneracy) that generalize to cluttered scenes, Kinetics video, and ViT-H.
We complement and go beyond both studies by contrasting continuous closed-ring direction against open-manifold speed and acceleration under strictly interior held-out-value interpolation, isolating spatial pooling dilution and trajectory-mask label leakage, finding that all three variables share comparable ${\sim}70$-readout redundancy once rank-$2$ accounting is controlled, uncovering an emergent $m \in \{1, 2, 4\}$ Fourier axis-of-motion ladder, and diagnosing how downstream attention rotation and ring topology govern steering all the way through \vjepa{}'s own latent predictor.

\paragraph{Mechanistic interpretability across foundation models.}
Most large-scale mechanistic interpretability efforts to date have centered on autoregressive text models: dictionary learning with sparse autoencoders (SAEs) has scaled from small transformers~\citep{bricken2023monosemanticity} to frontier production LLMs~\citep{templeton2024scaling,gao2024scaling,lieberum2024gemmascope}, alongside circuit tracing~\citep{lindsey2025biology} and top-down representation engineering~\citep{zou2023representation}.
Yet understanding and causally controlling physical dynamics requires bringing the same mechanistic discipline to non-generative, latent-prediction world models.
Rather than treating interpretability as an LLM-specific toolkit, we extend causal sublayer tracing and geometric intervention to a frontier self-supervised video world model, asking not merely which physical variables are linearly readable, but how internal edits propagate through attention and MLP blocks to govern future latent predictions.

\paragraph{Linear representations, nullspace projection, and cyclic geometry.}
The linear representation hypothesis formalizes concepts as directions or linear subspaces in activation space~\citep{park2024linear}, and iterative nullspace projection (INLP)~\citep{ravfogel2020null} quantifies how many independent linear directions carry a target attribute.
However, mounting evidence shows that not all learned features are one-dimensionally linear: transformers form circular Fourier circuits for modular arithmetic~\citep{nanda2023progress} and embed cyclic concepts such as days of the week and months of the year on curved, multi-dimensional rings in LLMs~\citep{engels2025not}.
We uncover an analogous, network-generated Fourier ladder at $m \in \{1, 2, 4\}$ inside a frozen video encoder, cleanly dissociating $180^\circ$-antisymmetric motion direction ($m=1$) from an emergent $180^\circ$-invariant motion axis ($m=2, 4$), while separating low-dimensional \emph{manifold shape} ($2$--$4$D) from high-dimensional \emph{single-clip readout} (${\sim}70$ readouts used to suppress nuisance variation).

\paragraph{Activation steering, feature clamping, and manifold control.}
Inference-time steering in LLMs commonly relies on adding linear concept vectors (via activation engineering~\citep{turner2023activation}, representation control~\citep{zou2023representation}, or contrastive activation addition~\citep{rimsky2024steering}) or repeatedly asserting target features across layers via continuous feature clamping~\citep{templeton2024scaling}.
Recognizing that straight-line edits cut through off-manifold regions and induce unnatural transitions, \citet{wurgaft2026manifold} introduced \emph{manifold steering}, which fits cubic splines through per-concept activation centroids in $64$-D PCA space and interpolates in intrinsic manifold coordinates while preserving orthogonal residuals (see also \citet{raval2026curveball} for polynomial kernel PCA steering in curved LLM spaces).
\citet{wurgaft2026manifold} established an approximate isometry between activation and behavior manifolds across both LLMs (cyclic, sequential, and grid tasks) and a video world model trained on physical dynamics (a ball rolling in a valley).
We adopt their centroid-spline steering method directly and advance this geometric steering line in four new directions inside frozen \vjepa{}: (i)~contrasting closed-ring direction against matched open-manifold speed and acceleration controls in the same encoder provides evidence that \emph{global topology} (an unoccupied ring interior), rather than curvature or off-manifold distance alone, is a primary driver of mid-path breakdown, and characterizes the harmonic structure of the resulting ``ghost state''; (ii)~moving beyond shared-endpoint path interpolation to single-step target steering against multi-probe linear edits~\citep{joseph2026interpreting} uncovers a static-to-dynamic ranking reversal and points to downstream \emph{self-attention rotation} via half-block causal instrumentation as the main mechanism undoing Euclidean edits; (iii)~benchmarking one-shot manifold steering against multi-layer continuous feature clamping~\citep{templeton2024scaling} shows a single on-manifold edit wins at comparable perturbation cost; and (iv)~driving \vjepa{}'s $12$-layer predictor demonstrates that a single encoder spline edit redirects non-generative forward latent forecasts where multi-probe linear steering fails.

\section{Experimental Setup and Methodological Controls}
\label{sec:setup}

To separate genuine properties of the model's physics representations from measurement artefacts, we pair a frozen video world model with controlled synthetic stimuli, explicit spatial pooling controls, and held-out interpolation splits.

\subsection{Model and Residual-Stream Extraction}
\label{sec:setup_model}
We study the frozen \vjepa{} ViT-L/16-256 checkpoint (\texttt{facebook/vjepa2-vitl-fpc64-256})~\citep{assran2025vjepa2}.
The encoder has $24$ transformer blocks with hidden dimension $D = 1024$ ($326\mathrm{M}$ parameters), spatial patch size $16 \times 16$, and temporal tubelet size $2$.
Alongside the encoder, the checkpoint ships a driveable $12$-layer latent predictor ($d = 384$) that forecasts masked encoder tokens directly in latent space; we use this predictor in \cref{sec:manifold_control} to measure downstream behavioral steering.

Each input clip has $16$ RGB frames at $256 \times 256$ resolution ($24\;\mathrm{fps}$, total duration $0.625\;\mathrm{s}$), yielding $8$ temporal $\times 16 \times 16$ spatial $= 2{,}048$ tokens.
Because the frames are already $256 \times 256$, we apply standard ImageNet normalization directly and bypass the default resize-to-$292$-and-center-crop preprocessor, which would discard roughly $12\%$ of each frame's border.
We record \emph{26} residual-stream states per clip: indices $0$ through $24$ store the residual stream at each block boundary \emph{before} the final LayerNorm (where token norms remain mutually consistent, e.g., $\norm{h_{24}} \approx 6{,}987$), while index $25$ stores the \emph{post}-LayerNorm output (\texttt{last\_hidden\_state}, $\approx 4{,}278$).
Keeping state~$25$ separate avoids an artificial final-layer kink on layerwise curves.
Although the checkpoint was pretrained on $64$-frame clips (\texttt{fpc64}), all primary experiments feed native $16$-frame clips; we discuss the $64$-frame ablation as future work in \cref{sec:discussion}.

\subsection{Controlled Synthetic Physics Datasets}
\label{sec:setup_data}
We evaluate three controlled 2D motion datasets totaling $4{,}572$ clips (\cref{tab:datasets}), each depicting a single high-contrast orange disk (apparent area ${\sim}335\;\mathrm{px}$, diameter ${\sim}21\;\mathrm{px}$, covering only ${\sim}1.3$ of $256$ spatial patches per frame) moving on an empty background at world scale ${\sim}20\;\mathrm{px/(m/s)}$ over $16$ frames.
Nuisance factors, including starting position and (in scalar datasets) travel angle, are statistically decorrelated from the target label ($|r| < 0.07$).
Two structural properties of the stimuli are central to our analysis: (i)~speed and acceleration are \emph{mutually exclusive} across the three primary datasets (no clip has both non-zero), preventing direct probing of their kinematic coupling $v = v_0 + at$, and (ii)~integer-pixel rendering creates a sub-pixel resolution floor at the bottom of the speed range ($<0.05\;\mathrm{px/frame}$).

\begin{table}[t]
\centering
\caption{Summary of the three synthetic physics datasets ($4{,}572$ clips total; $16$ frames, $256 \times 256$, $24\;\mathrm{fps}$). All three span the same $64$ evenly spaced motion directions $\dir \in [0^\circ, 360^\circ)$ (step $5.625^\circ$), with nuisance variables decorrelated from targets ($|r| < 0.07$).}
\label{tab:datasets}
\small
\begin{tabular}{l r c l l}
\toprule
Dataset & Clips & Unique values & Target range & Motion regime \\
\midrule
\texttt{direction}    & 1,500 & 64 & $\dir \in [0^\circ, 360^\circ)$ & 750 velocity / 750 acceleration \\
\texttt{speed}        & 1,536 & 64 ($\times 24$ reps) & $\spd \in [0.25, 4.0]\;\mathrm{m/s}$ & Constant velocity ($\acc \equiv 0$) \\
\texttt{acceleration} & 1,536 & 64 ($\times 24$ reps) & $\acc \in [0.25, 10.0]\;\mathrm{m/s}^2$ & From rest ($\spd_0 \equiv 0$) \\
\bottomrule
\end{tabular}
\end{table}

\subsection{Spatial Pooling Confound and Tracker-Only Oracle Ceiling}
\label{sec:setup_pooling}
Because the moving disk occupies less than $1\%$ of the $256$ spatial patches in each frame, how spatial tokens are pooled before probing substantially alters layerwise curves.
For every clip and residual state, we retain the $8$ temporal tokens and compare three spatial pooling operators (temporally averaged prior to linear probing):
\begin{itemize}
    \item \textbf{Uniform spatial mean (\pooltmean{}):} Averages all $256$ spatial patches per timestep. This matches standard probing practice but dilutes the moving object below $1\%$ of the pooled vector, flattening early layers and shifting the apparent best layer by up to $6$ blocks (e.g., speed peaks at layer~$19$ under \pooltmean{} versus layer~$14$ under \poolsal{}; \cref{tab:pooling_oracle}).
    \item \textbf{Top-$8$ salient patches (\poolsal{}, leak-free default):} Ranks spatial patches within each timestep by their deviation from that timestep's mean token, $\norm{g_{t,i} - \bar{g}_t}$, and averages the top $K = 8$ patches. Because this ranking uses only encoder activations and never touches labels, it is completely leak-free while recovering the true object patches with recall $1.00$ through layer~$12$ and $\ge 0.89$ at layer~$24$. Hard top-$K$ selection is essential: soft deviation-proportional weights flatten with depth and collapse onto \pooltmean{} ($\cos(\pooltmean, \poolsal) = 1.000$).
    \item \textbf{Tracker-selected patches (\poolobj{}, excluded from claims):} Averages patches selected by a color-based disk tracker. Because the selection mask derives from the disk trajectory (which \emph{is} the label), positional embeddings leak target information into the pooled vector even for an uninformative encoder.
\end{itemize}

To quantify this leak directly, we construct a \textbf{tracker-only oracle} that fits the exact same ridge probe to nonlinear trajectory features computed purely from the disk centroids (tubelet displacement norms, velocity differences, and unit displacement vectors), with \emph{no encoder activations at all}.
As shown in \cref{tab:pooling_oracle}, the tracker-only oracle beats every encoder probe across all three variables ($1.19^\circ$, $0.011\;\mathrm{m/s}$, $0.036\;\mathrm{m/s}^2$; $R^2 \ge 0.999$).
This establishes two methodological rules: first, \poolobj{} cannot be cited as evidence about \vjepa{}'s internal representation, so all primary claims and layer selections use leak-free \poolsal{} (reported alongside \pooltmean{}); second, the oracle acts as a task ceiling showing how much recoverable motion signal \vjepa{} loses relative to perfect tracking ($\sim 2\times$ on direction and $4$--$5\times$ on speed and acceleration).

\begin{table}[t]
\centering
\caption{Best held-out-value probe errors across spatial poolings and the tracker-only oracle ceiling (no encoder features). Uniform pooling (\pooltmean{}) shifts peak layers by up to $6$ blocks; tracker-masked pooling (\poolobj{}) is excluded because the trajectory mask alone beats every encoder probe.}
\label{tab:pooling_oracle}
\footnotesize
\setlength{\tabcolsep}{5pt}
\begin{tabular}{l c c c c}
\toprule
Method & Direction (circ.\ MAE) & Speed (m/s) & Accel.\ ($\mathrm{m/s}^2$) & Leak? \\
\midrule
\pooltmean{} (uniform mean) & $2.75^\circ$ (L14) & $0.063$ (L19) & $0.169$ (L20) & No \\
\textbf{\poolsal{} (top-8 salient, default)} & $\mathbf{2.57^\circ}$ \textbf{(L16)} & $\mathbf{0.056}$ \textbf{(L14)} & $\mathbf{0.153}$ \textbf{(L14)} & \textbf{No} \\
\poolobj{} (tracker-masked) & $2.12^\circ$ (L15) & $0.049$ (L23) & $0.154$ (L18) & Yes (excl.) \\
\midrule
Tracker-only oracle (no encoder) & $1.19^\circ$ ($R^2{=}0.999$) & $0.011$ ($R^2{=}1.000$) & $0.036$ ($R^2{=}1.000$) & Ceiling \\
\bottomrule
\end{tabular}
\end{table}

\subsection{Held-Out Evaluation Splits, Probes, and Circular Metrics}
\label{sec:setup_splits}
Because each dataset contains $64$ discrete target values repeated ${\sim}24$ times, a random clip-level split places identical target values in both train and test sets, allowing a probe to memorize discrete clusters rather than capture continuous physical structure.
We therefore define three independent held-out axes:
\begin{enumerate}
    \item \textbf{Held-out values (\texttt{value}, headline axis):} Holds out $15$ of the $64$ unique target values in an interleaved, strictly interior pattern (never the minimum or maximum; $49$ train, $8$ validation, $7$ test values). Every headline probe, nullspace curve, and spline steering test uses this split, ensuring evaluation measures genuine continuous \emph{interpolation}.
    \item \textbf{Held-out clips (\texttt{clip}):} Holds out $25\%$ of clips within every value to test nuisance generalization (start position and motion regime) and to support $10$-decile error stratification where all $64$ values must appear at test time.
    \item \textbf{Extrapolation (\texttt{extrap}):} Holds out the top $15\%$ of target values, reported separately.
\end{enumerate}

\paragraph{Probes and non-degenerate circular metrics.}
All linear probes are standardized ridge regressions $\hat{y} = (x - \mu) W + b$ with regularization strength $\alpha$ chosen on the validation split.
Scalar targets ($\spd, \acc$) are regressed directly in $\R$ and evaluated by MAE and $R^2$.
Cyclic direction $\dir$ is regressed as the unit-circle embedding $y = (\sin\dir, \cos\dir) \in \R^2$.
While circular MAE ($\operatorname{atan2}(\hat{y}_1, \hat{y}_2)$) is accurate when predictions remain confident, it becomes degenerate when an off-manifold intervention drives the predicted vector toward zero norm: near the origin, the recovered angle is dominated by tiny noise, causing two legitimately fitted probes to score the exact same collapsed state at $13^\circ$ versus $91^\circ$.
Accordingly, all causal propagation and off-manifold steering experiments report two non-degenerate metrics that behave smoothly at zero: \textbf{readout certainty} $\norm{\hat{y}}$ ($\approx 1$ for confident natural clips, $\approx 0$ when direction collapses) and \textbf{target alignment} $\langle \hat{y}, u_{\text{target}} \rangle$ ($+1$ for exact alignment with the intended unit vector $u_{\text{target}}$, $0$ for zero directional information).

With these pooling controls, held-out interpolation splits, and non-degenerate circular metrics in place, we now examine where and how frozen \vjepa{} encodes all three physical variables.

\section{Linear Representations, Redundancy, and Ring Geometry}
\label{sec:representations}

We first establish where and how frozen \vjepa{} encodes direction ($\dir$), speed ($\spd$), and acceleration ($\acc$), separating single-clip readout dimensionality from the intrinsic geometry of the underlying manifolds.

\subsection{Layerwise Decodability, Early Motion, and Resolution Limits}
\label{sec:rep_decodability}
\begin{figure}[t]
\centering
\includegraphics[width=0.98\linewidth]{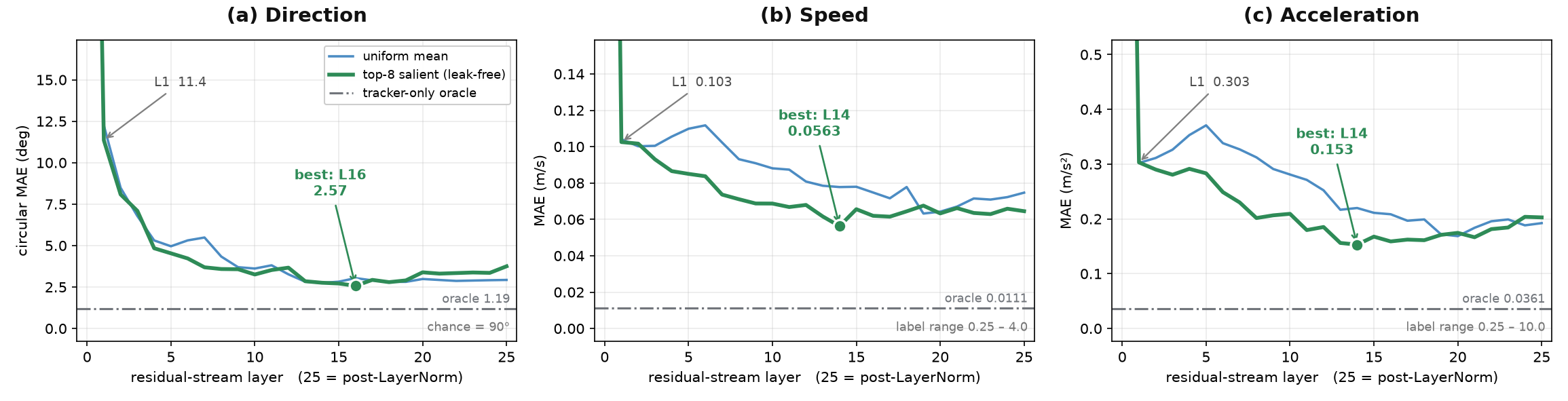}
\caption{Layerwise linear probing across residual-stream states ($1$--$24$ pre-LayerNorm; $25$ post-LayerNorm; layer~$0$ omitted as off-scale) on strictly interior held-out values for \textbf{(a)}~direction, \textbf{(b)}~speed, and \textbf{(c)}~acceleration under \poolsal{} (green) and \pooltmean{} (blue) pooling versus the tracker-only oracle ceiling (dash-dot line).}
\label{fig:layer_sweep}
\end{figure}

Using the leak-free \poolsal{} features ($D = 1024$) and strictly interior held-out \texttt{value} splits from \cref{sec:setup}, we first sweep standardized ridge probes across all $26$ cached residual-stream states alongside \pooltmean{} and the tracker-only oracle.
Under this protocol, all three physical variables are strongly linearly decodable from frozen \vjepa{} activations (\cref{tab:layer_decodability,fig:layer_sweep}).
Under leak-free \poolsal{} pooling, probe error drops steeply from the raw patch embeddings at layer~$0$ (no attention) to layer~$1$ (a single attention block), then improves smoothly to a mid-depth plateau: direction reaches $2.57^\circ$ circular MAE ($R^2 = 0.992$) at layer~$16$ (\cref{fig:layer_sweep}(a)), speed reaches $0.056\;\mathrm{m/s}$ ($R^2 = 0.994$) at layer~$14$ (\cref{fig:layer_sweep}(b)), and acceleration reaches $0.153\;\mathrm{m/s}^2$ ($R^2 = 0.994$) at layer~$14$ (\cref{fig:layer_sweep}(c)).
On the native error metric, both scalars come within $2\times$ of their best accuracy already at layer~$1$, and direction does so by layer~$4$; all three reach within $1.2\times$ of their best by layers~$11$--$13$.

\begin{table}[t]
\centering
\caption{Held-out-value linear probing across depth (\poolsal{} pooling) versus the tracker-only oracle ceiling. Chance for direction is $90^\circ$. Layer~$0$ is the raw patch embedding before the first attention block.}
\label{tab:layer_decodability}
\footnotesize
\setlength{\tabcolsep}{5pt}
\begin{tabular}{l r r c r r r}
\toprule
Variable & Layer 0 & Layer 1 & Best layer & Best error & $R^2$ & Tracker oracle \\
\midrule
Direction (circ.\ MAE) & $66.9^\circ$ & $11.4^\circ$ & L16 & $\mathbf{2.57^\circ}$ & $0.992$ & $1.19^\circ$ \\
Speed (MAE, m/s)       & $0.822$      & $0.103$      & L14 & $\mathbf{0.056}$      & $0.994$ & $0.011$ \\
Acceleration (MAE, $\mathrm{m/s}^2$) & $2.137$ & $0.303$ & L14 & $\mathbf{0.153}$  & $0.994$ & $0.036$ \\
\bottomrule
\end{tabular}
\end{table}

\paragraph{Direction emerges at layer~1 without a sharp mid-depth jump, and is not explained by static position alone.}
Unlike \citet{joseph2026interpreting}, who report direction emerging only at a sharp intermediate-depth transition on more complex scenes, here a single attention block drives direction error from $66.9^\circ$ to $11.4^\circ$ followed by a smooth glide to $2.57^\circ$.
To test whether early probes could simply be reading static object \emph{position} rather than \emph{motion}, we probe the disk tracker centroids directly with no encoder features: frame-$0$ centroid alone sits at pure chance ($86.27^\circ$, $R^2 = -0.015$), final-frame centroid reaches only $52.20^\circ$ ($R^2 = 0.310$), whereas full displacement $(x, y)$ reaches $8.21^\circ$ ($R^2 = 0.667$) and unit displacement reaches $6.71^\circ$ ($R^2 = 0.937$).
This indicates that the layer-$1$ encoder probe ($11.4^\circ$) relies on temporal displacement rather than static starting position alone; its early accessibility most likely reflects the simplicity of a single high-contrast object on an empty background.

\paragraph{Low-speed resolution floor.}
Stratifying speed error into deciles on the \texttt{clip} axis (where all $64$ label values appear at test time; full curves in \cref{app:extended}) reveals roughly constant absolute precision (MAE $0.059$--$0.075\;\mathrm{m/s}$ across the range), which translates into a ${\sim}9\times$ degradation in \emph{relative} error at the low end ($17.6\%$ at $0.40\;\mathrm{m/s}$ vs.\ $2.0\%$ at $3.82\;\mathrm{m/s}$), matching the pixel-quantized sub-pixel steps ($<0.05\;\mathrm{px/frame}$) at the bottom of the speed range.

\subsection{Equal Redundancy Across Variables Once Readout Rank Is Accounted For}
\label{sec:rep_inlp}
\begin{figure}[t]
\centering
\includegraphics[width=0.95\linewidth]{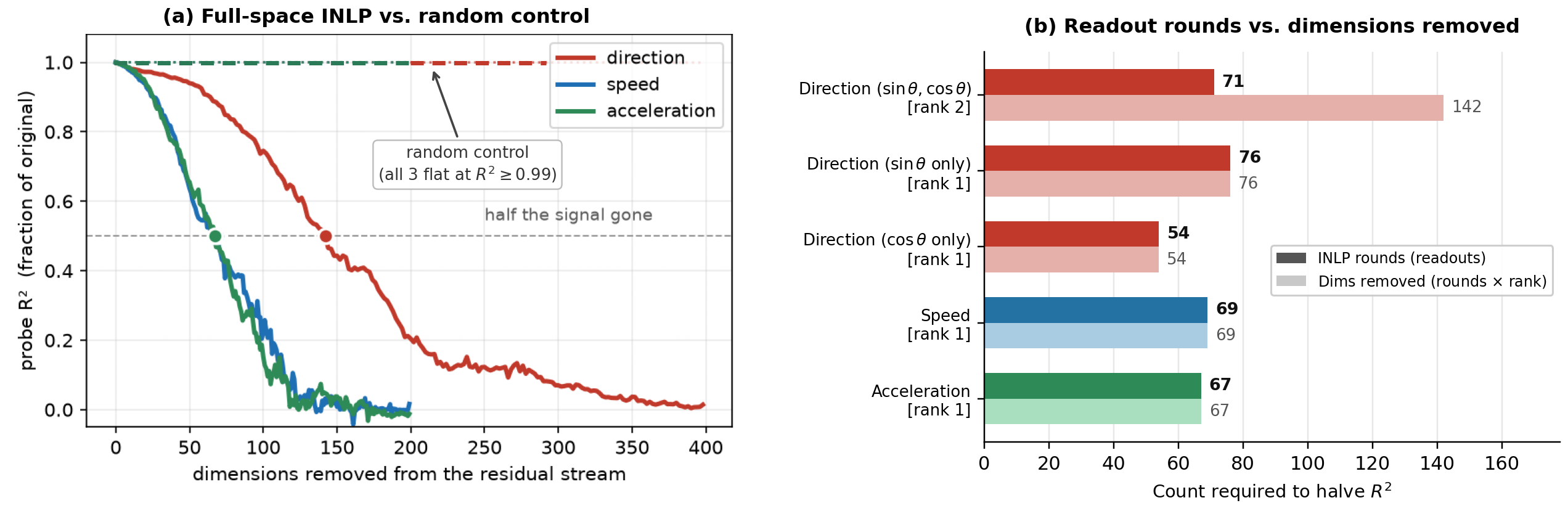}
\caption{\textbf{(a)} Iterative nullspace projection (INLP) in the full $1024$-D residual stream versus matched random-subspace removal: probe-directed removal (solid curves) erases each variable ($R^2 \to 0.01$), while random removal (dashed lines along $y = 1.0$) remains flat ($R^2 \ge 0.991$). \textbf{(b)} Independent INLP rounds versus raw dimensions removed to halve $R^2$, including $1$-D $\sin\dir$ and $\cos\dir$ controls confirming that direction's $2\times$ dimension count reflects rank-$2$ readout accounting rather than higher redundancy.}
\label{fig:nullspace}
\end{figure}

Layerwise probing confirms that all three variables are linearly readable, but does not reveal how widely each variable is distributed across the $1024$-D residual stream.
Prior work argued that direction occupies a uniquely redundant, high-dimensional subspace compared to scalar kinematics~\citep{joseph2026interpreting}.
To test this directly, we run iterative nullspace projection (INLP)~\citep{ravfogel2020null} in the full $1024$-D residual stream at each variable's selected layer, comparing probe-directed removal against a matched random-subspace removal control (\cref{fig:nullspace}(a), \cref{tab:inlp}).
Across all three variables, probe-directed projection drives test $R^2$ cleanly from $0.99$ to $0.01$ (direction circular MAE rises from $2.6^\circ$ to $80^\circ$), whereas removing the exact same number of random directions leaves $R^2$ flat at $0.991$--$0.993$.
All three variables are therefore carried by highly redundant, distributed population codes.

\begin{table}[t]
\centering
\caption{Full-space ($1024$-D) INLP redundancy across variables and $1$-D direction readout controls. Counting \emph{rounds} (independent readouts) rather than raw dimensions reveals equal redundancy (${\sim}67$--$71$ rounds to halve $R^2$); direction's $2\times$ dimension count is rank-$2$ $(\sin\dir, \cos\dir)$ bookkeeping.}
\label{tab:inlp}
\footnotesize
\setlength{\tabcolsep}{5pt}
\begin{tabular}{l c r r r r r}
\toprule
Target & Rank & $R^2_0$ & Dims (50\%) & \textbf{Rounds (50\%)} & Dims (10\%) & Rand.\ ctrl $R^2$ \\
\midrule
Direction $(\sin\dir, \cos\dir)$ & 2 & $0.992$ & $142$ & \textbf{71} & $266$ & $0.991$ \\
Speed $\spd$                     & 1 & $0.994$ & $69$  & \textbf{69} & $114$ & $0.993$ \\
Acceleration $\acc$              & 1 & $0.994$ & $67$  & \textbf{67} & $103$ & $0.993$ \\
\midrule
Direction, $\sin\dir$ alone (ctrl) & 1 & ---   & $76$  & \textbf{76} & ---   & --- \\
Direction, $\cos\dir$ alone (ctrl) & 1 & ---   & $54$  & \textbf{54} & ---   & --- \\
\bottomrule
\end{tabular}
\end{table}

\paragraph{Readout rank vs.\ representational redundancy.}
Naively comparing \emph{dimensions removed} suggests direction occupies twice the subspace of speed or acceleration ($142$ vs.\ $69$ and $67$ dimensions to halve $R^2$).
However, each INLP round removes one probe's readout subspace, whose rank is set by the \emph{target} rather than the representation: rank~$2$ for $(\sin\dir, \cos\dir)$ versus rank~$1$ for a scalar.
Counting independent readouts (\textbf{rounds}) instead gives \textbf{$71$, $69$, and $67$}, virtually identical across all three variables (\cref{fig:nullspace}(b), \cref{tab:inlp}).
We test this directly by running INLP on $1$-D direction targets on the exact same layer and splits: $\sin\dir$ alone requires $76$ dimensions and $\cos\dir$ alone requires $54$, squarely in the scalar range (\cref{fig:nullspace}(b)).
Only a modest ${\sim}1.2\times$ tail asymmetry survives at the $10\%$ $R^2$ threshold ($133$ rounds for direction vs.\ $114$ and $103$ for the scalars).
This sharpens \citet{joseph2026interpreting}: these controls suggest that all three variables have comparable redundancy at the $50\%$ threshold, pointing to cyclic $2$-D geometry rather than substantially higher redundancy as the primary distinction.

\subsection{Ring Geometry and the Emergent Fourier Axis-of-Motion Ladder}
\label{sec:rep_ring}
\begin{figure}[t]
\centering
\includegraphics[width=0.98\linewidth]{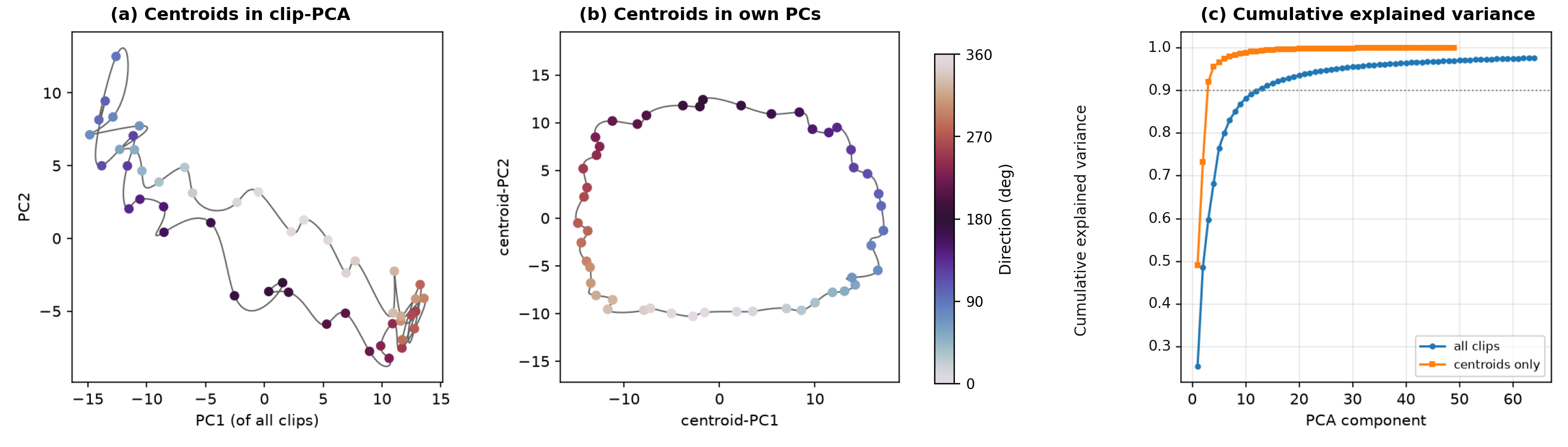}
\caption{Geometry of the direction manifold at layer~$16$ (\poolsal{}). \textbf{(a)}~Per-angle centroids projected into the top-$2$ clip-PCA plane appear tangled due to within-value nuisance variance. \textbf{(b)}~Projected onto their own top-$2$ principal axes, the $64$ centroids trace a smooth closed ring colored by direction $\dir$. \textbf{(c)}~Cumulative explained variance separates low-dimensional centroid shape ($95.6\%$ in $4$ PCs) from higher-dimensional single-clip variance.}
\label{fig:manifold_dir}
\end{figure}

If direction requires ${\sim}70$ readouts to erase in single-clip space, what is the actual shape of its manifold?
Probing layer-$16$ activations projected onto the top-$k$ clip principal components yields only $R^2 = 0.441$ at $k = 2$ (rising to $0.854$ at $k = 4$, $0.959$ at $k = 8$, and $0.980$ at $k = 64$), confirming that single-clip direction representations do not lie on a flat 2D plane.
Crucially, however, \emph{manifold shape} and \emph{single-clip readout dimensionality} are distinct quantities.
In raw clip PCA, the top $2$ and $4$ PCs explain $48.6\%$ and $68.3\%$ of variance because individual clips are dominated by nuisance factors (starting position, speed, and motion regime), making the $64$ centroids appear tangled in the clip-PCA plane (\cref{fig:manifold_dir}(a)).
Averaging activations within each of the $64$ angles removes this nuisance variance, and a clean \textbf{closed $2$--$4$D ring} emerges in the centroids' own principal axes (\cref{fig:manifold_dir}(b)), where the top $2$ and $4$ centroid PCs capture $73.3\%$ and $95.6\%$ of centroid variance (\cref{fig:manifold_dir}(c)).
In sharp contrast, applying the exact same centroid projection to speed and acceleration at layer~$14$ yields smooth, monotonic \emph{open} arcs with no closed loop or hollow interior (over $95\%$ of centroid variance captured in $2$--$3$ PCs; \cref{fig:app_manifold_speed,fig:app_manifold_acceleration}).
Thus, while all three variables share equal readout redundancy, they split cleanly by topology: open curves for the scalars versus a closed ring for direction.

\begin{figure}[t]
\centering
\includegraphics[width=0.98\linewidth]{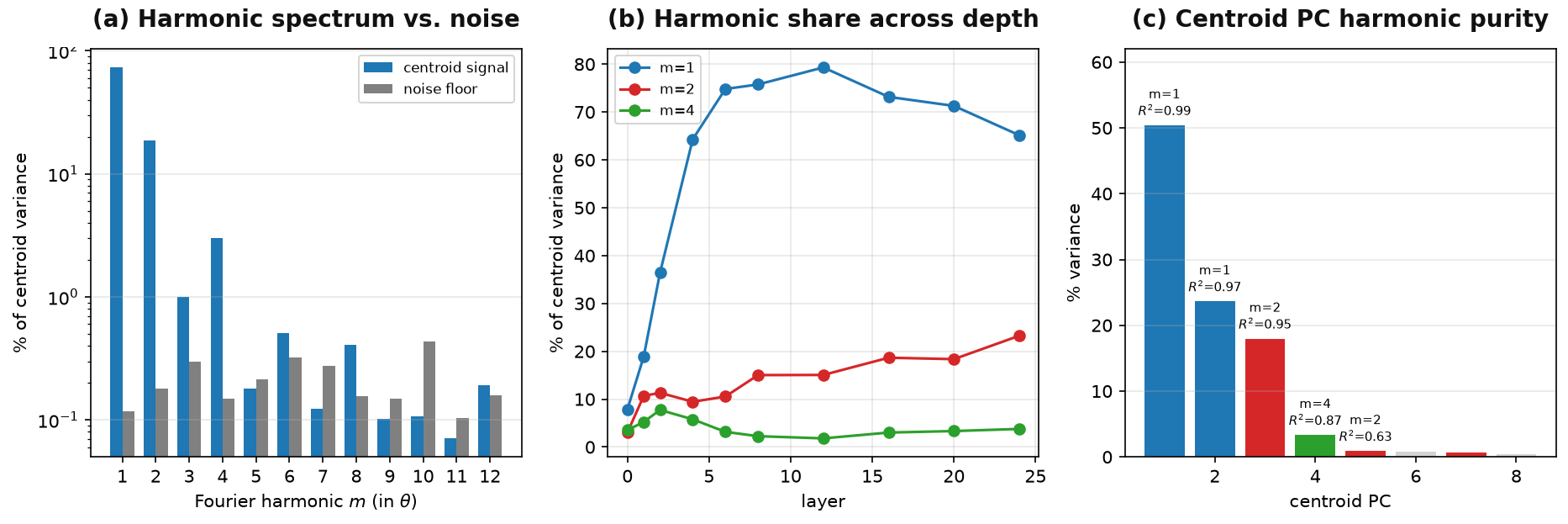}
\caption{Fourier analysis of the $64$ equally spaced direction centroids at layer~$16$ (\poolsal{}). \textbf{(a)}~Harmonic energy spectrum versus a half-split repetition noise floor: only $m \in \{1, 2, 4\}$ clear the noise while $m=3$ sits at the floor. \textbf{(b)}~Share of centroid variance across depth showing the $180^\circ$-invariant $m=2$ axis harmonic growing monotonically from layer~$0$ to layer~$24$. \textbf{(c)}~Harmonic purity of individual centroid PCs (PC1--2 capture $m=1$, PC3 captures $m=2$, PC4 captures $m=4$).}
\label{fig:harmonics_dir}
\end{figure}

\paragraph{A network-generated Fourier ladder at $m \in \{1, 2, 4\}$.}
Because the $64$ directions are equally spaced around $[0^\circ, 360^\circ)$, a discrete Fourier transform (DFT) of the layer-$16$ centroids directly reveals the ring's harmonic structure, with a half-split repetition noise floor (\cref{fig:harmonics_dir}):
\begin{itemize}
    \item \textbf{Harmonic energy and SNR (\cref{fig:harmonics_dir}(a)):} Centroid energy concentrates almost exclusively in $m = 1$ ($73.2\%$, $\mathrm{SNR} = 626$), $m = 2$ ($18.7\%$, $\mathrm{SNR} = 103$), and $m = 4$ ($3.0\%$, $\mathrm{SNR} = 20$), whereas $m = 3$ sits at the noise floor ($1.0\%$, $\mathrm{SNR} = 3.4$) and all $m \ge 5$ remain below $0.5\%$.
    \item \textbf{PC-to-harmonic alignment and $180^\circ$ parity (\cref{fig:harmonics_dir}(c)):} Individual centroid PCs align almost purely with single harmonics: PC1 ($50.4\%$ variance) and PC2 ($23.6\%$) capture $m = 1$ ($R^2 = 0.989, 0.967$), PC3 ($18.0\%$) captures $m = 2$ ($R^2 = 0.955$), and PC4 ($3.3\%$) captures $m = 4$ ($R^2 = 0.870$). Under a $180^\circ$ reversal ($\dir \mapsto \dir + 180^\circ$), PC1 \emph{anti-correlates} ($r = -0.966$, true direction), whereas PC3 and PC4 are \emph{invariant} ($r = +0.947$ and $+0.971$). That is, $m = 2, 4$ encode the \textbf{axis (line) of motion}, independent of which way the disk travels along it, mirroring the direction-selective versus orientation-selective distinction in visual neuroscience.
    \item \textbf{Primarily generated by the network (\cref{fig:harmonics_dir}(b)):} A DFT of the raw pixel trajectories is $97.0\%$ pure $m = 1$ with only $0.02\%$ energy at $m = 2$, making stimulus-level trajectory artefacts unlikely as the main source (though patch-grid orientation effects may contribute to the small $3.1\%$ L0 baseline). Inside \vjepa{}, $m = 2$ grows monotonically with depth: $3.1\%$ (L0) $\to 10.7\%$ (L1) $\to 15.0\%$ (L8) $\to 18.7\%$ (L16) $\to 23.2\%$ (L24).
\end{itemize}

Finally, this harmonic decomposition clarifies what the extra dimensions in \cref{sec:rep_inlp} actually do.
Higher harmonics carry no direction information on their own (PC3 alone gives $99.80^\circ$ circular MAE; PC4 alone gives $99.07^\circ$), and adding them to PC1--2 barely improves single-clip decoding ($12.57^\circ \to 11.12^\circ$ for PC1--4, versus $2.92^\circ$ at PC1--16 and $2.57^\circ$ in $1024$-D).
Thus the ${\sim}70$ redundant readouts are spent suppressing nuisance variation so the $m = 1$ signal can be read cleanly off a single clip, whereas the emergent $m = 2$ axis harmonic deforms the ring out of a flat plane and directly predicts the ``ghost state'' failure mode of linear steering that we uncover next.

\section{Why Linear Steering Fails: Topology, Ghost States, and Attention Rotation}
\label{sec:steering_geometry}

Having established that \vjepa{} encodes speed and acceleration on open curves and direction on a closed harmonic ring, we now test causal steering.
We uncover two distinct failure modes of linear interventions: straight-line paths across the closed ring collapse into unoccupied interior ``ghost states,'' while even valid-target multi-probe linear edits are rotated out of the readout subspace by downstream encoder attention.

\subsection{Multi-Probe Linear Steering, Moore--Penrose Geometry, and Leakage}
\label{sec:steer_multiprobe}
Following \citet{joseph2026interpreting}, we first evaluate \textbf{multi-probe linear steering}: we construct a steering subspace from $K$ linear probes trained on disjoint folds of training clips, leaving a separate held-out evaluation probe fitted on disjoint clips and evaluated on strictly held-out target values.
Stacking the $K$ basis probe readouts into $W \in \R^{M \times D}$ ($M = 2K$ for direction, $K$ for a scalar) with per-probe intercept $b$, the QR projection-and-solve step of \citet{joseph2026interpreting} solves the exact minimum-norm Euclidean problem:
\begin{equation}
    \min_{\Delta x \in \R^D} \norm{\Delta x}^2 \quad \text{subject to} \quad W(x + \Delta x) + b = y_{\mathrm{target}},
    \label{eq:moore_penrose}
\end{equation}
whose unique closed-form solution is the Moore--Penrose edit $\dxlin = W^+(y_{\mathrm{target}} - (Wx + b))$.
Across $K \in \{1, 4, 16, 32\}$, the stacked readouts remain full rank and well conditioned ($\kappa \le 14.0$), matching direct pseudo-inverse evaluation to $3.1 \times 10^{-14}$ with constraint residuals below $4 \times 10^{-15}$ and confirmed minimality in $30/30$ nullspace perturbation trials.

\begin{figure}[t]
\centering
\includegraphics[width=0.98\linewidth]{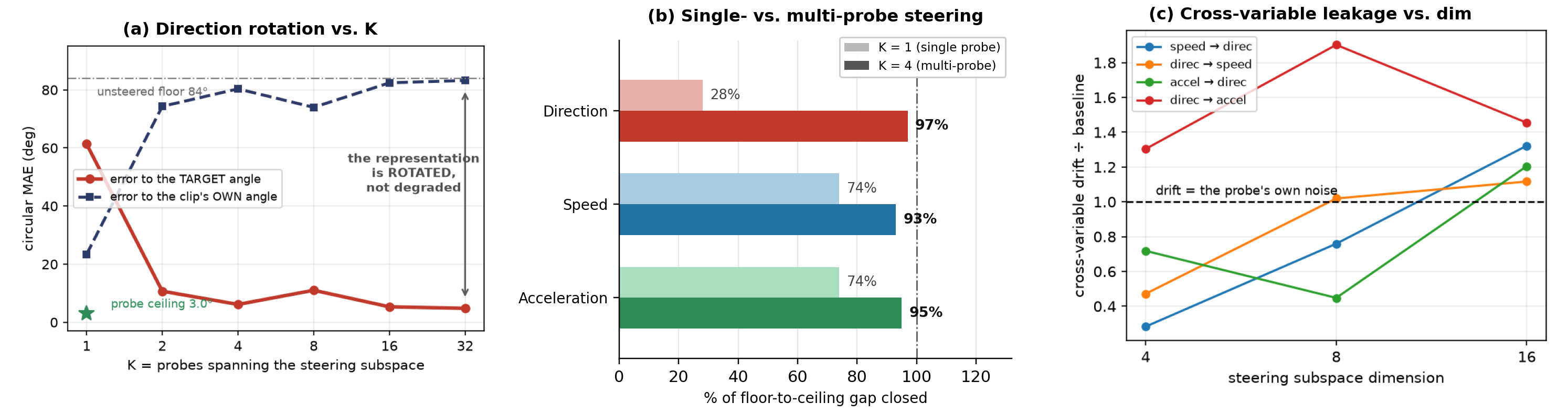}
\caption{Multi-probe linear subspace steering evaluated with held-out probes on held-out target values. \textbf{(a)}~For direction at layer~$16$, target error drops from $61.4^\circ$ ($K{=}1$) to $4.8^\circ$ ($K{=}32$) while own-label error rises symmetrically ($4.6^\circ \to 83.2^\circ$), consistent with genuine rotation rather than simple noise injection. \textbf{(b)}~A single probe ($K{=}1$) closes $74\%$ of the floor-to-ceiling gap for either scalar but only $28\%$ for direction. \textbf{(c)}~Enlarging the steering subspace monotonically degrades cross-variable specificity; by dimension~$16$, every estimable cross-variable pair leaks above the watched probe's baseline noise.}
\label{fig:steering_combined}
\end{figure}

Three findings emerge from this same-layer evaluation (\cref{fig:steering_combined}):
\begin{itemize}
    \item \textbf{Coordinated control rotates the code (\cref{fig:steering_combined}(a)):} For direction, increasing $K$ drives target circular MAE from $61.4^\circ$ ($K{=}1$) down to $10.7^\circ$ ($K{=}2$), $6.1^\circ$ ($K{=}4$), $5.3^\circ$ ($K{=}16$), and $4.8^\circ$ ($K{=}32$; floor $84.0^\circ$, ceiling $3.0^\circ$--$5.3^\circ$). Simultaneously, error against each clip's \emph{own} original angle rises symmetrically ($4.6^\circ \to 83.2^\circ$) while readout certainty holds steady at ${\sim}0.93$, consistent with genuine rotation rather than simple noise injection.
    \item \textbf{Single-probe asymmetry (\cref{fig:steering_combined}(b)):} A single probe ($K{=}1$) closes $74\%$ of the floor-to-ceiling gap for speed ($0.334$ vs.\ $1.07$ floor) and acceleration ($0.849$ vs.\ $2.79$ floor), but only $28\%$ for direction ($61.4^\circ$). Direction requires $K \ge 2$ to control reliably.
    \item \textbf{Specificity cost of enlarging the subspace (\cref{fig:steering_combined}(c)):} We compare cross-variable drift at matched \emph{subspace dimension} (controlling for direction's $2\times$ readout rank) on fixed-size readout folds. Specificity degrades monotonically as subspace dimension grows: at dim~$4$, three of four estimable cells stay below $1.0\times$ the watched probe's own MAE ($0.28\times$--$0.72\times$, with $\dir \to \acc$ at $1.30\times$), whereas by dim~$16$ \emph{every} estimable cell leaks ($1.12\times$--$1.45\times$). (Speed$\leftrightarrow$acceleration cells are non-estimable because the two scalars are mutually exclusive in the primary datasets.)
\end{itemize}

Crucially, \cref{eq:moore_penrose} minimizes Euclidean norm in the ambient $1024$-D space, which knows nothing about where real activations actually lie.
This geometric blindness raises two distinct questions under live forward propagation:
first, what happens when a straight linear path moves \emph{across} the activation manifold (\cref{sec:steer_topology});
and second, what happens when a $K = 16$ multi-probe linear edit jumps directly to a valid target endpoint (\cref{sec:steer_mechanism})?

\subsection{Topology Over Curvature in Off-Manifold Breakdown}
\label{sec:steer_topology}
To answer the first question, we adopt the manifold-steering method of \citet{wurgaft2026manifold}: we project training activations into a $64$-D PCA subspace, compute per-value centroids, and fit cubic splines through them (using a periodic boundary condition to close the $[0^\circ, 360^\circ)$ direction ring, and natural open splines for speed and acceleration).
Following their path-interpolation protocol, for any source activation and held-out target value we compare two routes parameterized by $t \in [0, 1]$ while preserving each clip's off-manifold residual: an \emph{on-manifold} path walking along the spline in intrinsic coordinates versus a \emph{linear chord} interpolating straight between source and target.
At $t = 0$ and $t = 1$ the two routes coincide by construction, so any difference at intermediate $t$ isolates the path itself.

\begin{figure}[t]
\centering
\includegraphics[width=0.98\linewidth]{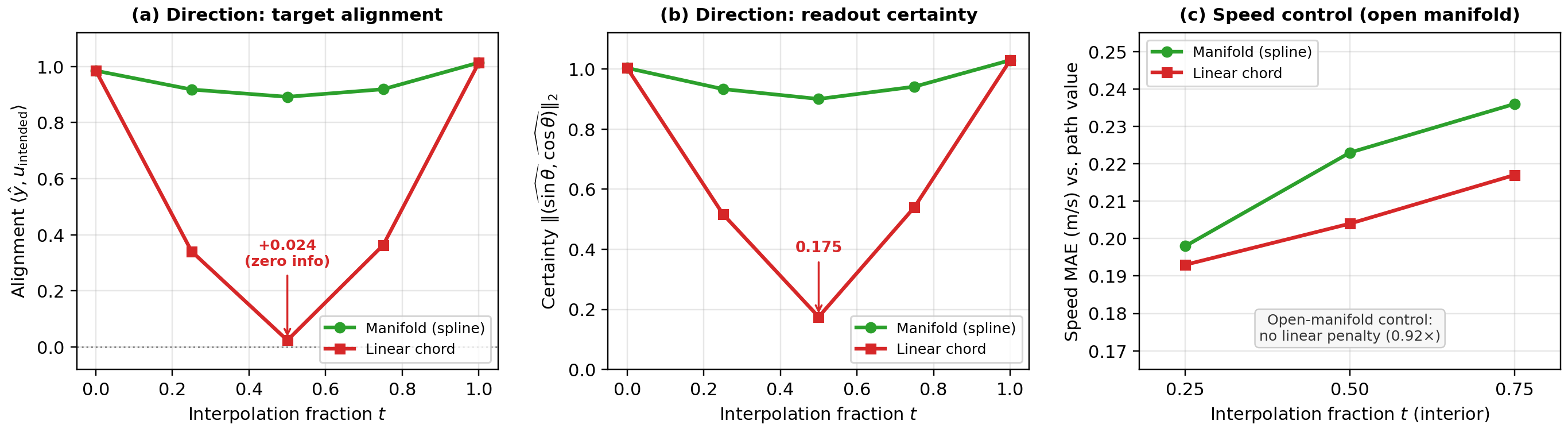}
\caption{Live residual-stream interpolation ($t \in [0, 1]$) comparing on-manifold spline paths against straight linear chords (endpoints coincide by construction). \textbf{(a,b)}~On the closed direction ring (edit L16, read L17), the linear chord collapses at $t = 0.5$ to alignment $+0.024$ and certainty $0.175$, while the spline path stays confident ($+0.892$, $0.900$). \textbf{(c)}~On the open speed manifold (edit L14, read L15), linear chords incur no penalty ($0.92\times$ manifold MAE), showing that topology rather than curvature drives breakdown.}
\label{fig:topology_vs_curvature}
\end{figure}

\paragraph{Curvature alone does not cause failure.}
Geometrically, \emph{all three} physical manifolds are strongly curved, with arclength-to-chord ratios of $6.59$ for direction, $4.68$ for speed, and $4.81$ for acceleration.
Across $150$ random value pairs, straight chords sit $80$--$117\times$ farther off-manifold than spline paths ($117\times$ for direction: $4.307$ vs.\ $0.037$; $87\times$ for speed: $1.626$ vs.\ $0.019$; $80\times$ for acceleration: $1.322$ vs.\ $0.016$; linear worse in $100\%$ of pairs for every variable).
Yet when we inject each intermediate state into the live residual stream and read one or two blocks downstream (\cref{fig:topology_vs_curvature}), we observe behavioral collapse \emph{only} for direction:
\begin{itemize}
    \item \textbf{Closed-ring direction collapses at mid-path (\cref{fig:topology_vs_curvature}(a,b)):} Injecting at layer~$16$ and reading at layer~$17$ toward the furthest held-out angle, the manifold route preserves high alignment ($+0.892$) and certainty ($0.900$) at $t = 0.5$, whereas the linear chord collapses to \textbf{zero directional information} (alignment $+0.024$, certainty $0.175$) in a symmetric V-shape bottoming out at $t = 0.5$.
    \item \textbf{Open-manifold scalars show zero penalty (\cref{fig:topology_vs_curvature}(c)):} Across three open-manifold controls (speed L14$\to$L15: $0.223$ manifold vs.\ $0.204$ linear MAE, $0.92\times$; speed L14$\to$L16: $0.297$ vs.\ $0.282$, $0.95\times$; acceleration L14$\to$L15: $0.601$ vs.\ $0.581$, $0.97\times$), linear chords suffer no degradation and are marginally more accurate.
\end{itemize}
These results indicate that off-manifold energy alone is \emph{not sufficient} to produce behavioral breakdown in our testbed.
A primary factor separating direction from the scalars appears to be \textbf{topology rather than curvature alone}: a chord across an open curved ribbon still decodes to a sensible intermediate speed, whereas a chord across a closed ring cuts through an interior that corresponds to no direction at all.

\begin{figure}[t]
\centering
\includegraphics[width=0.95\linewidth]{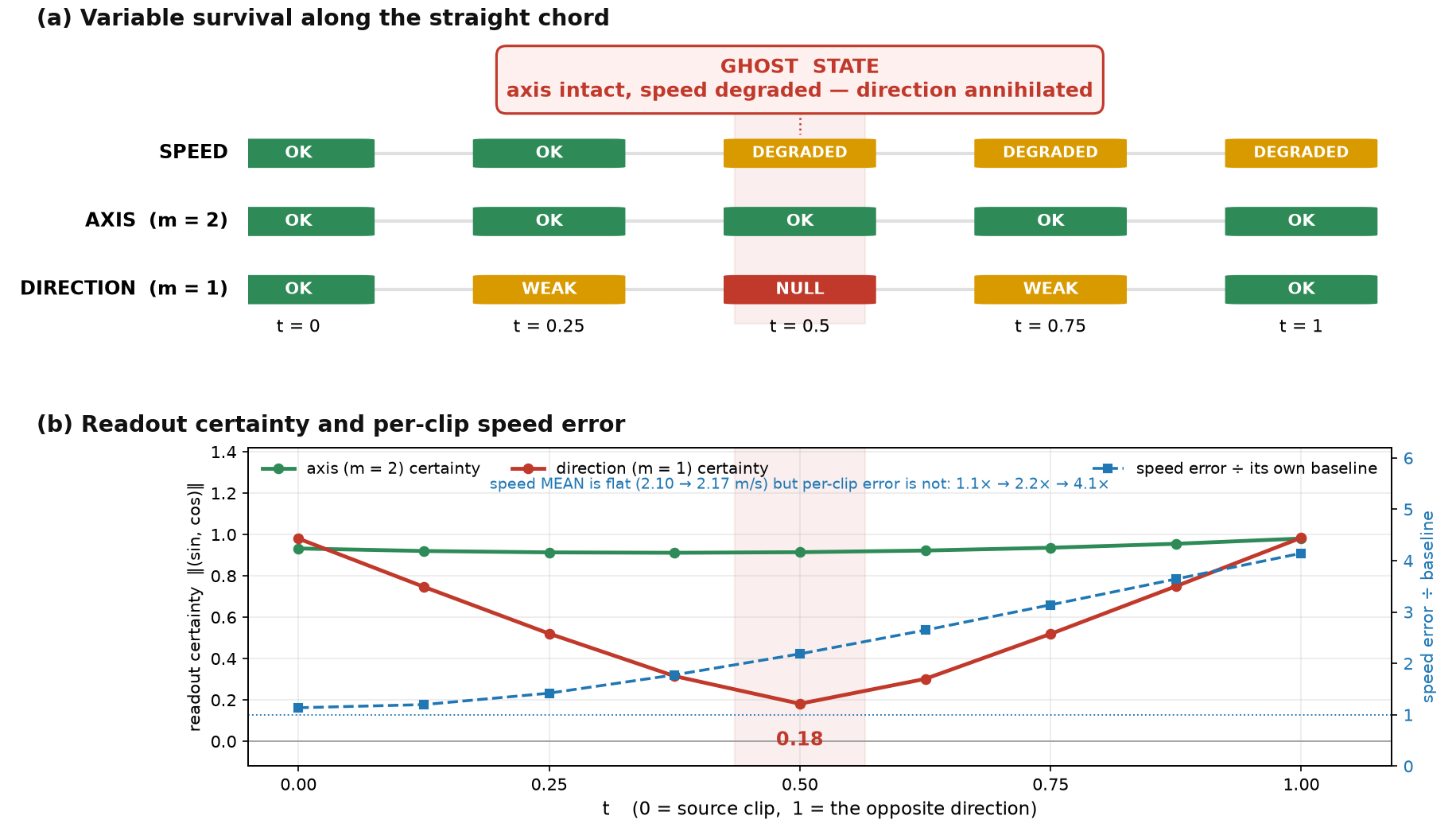}
\caption{Probing multiple physical variables along the straight chord reversing direction ($t = 0 \to 1$) on the decorrelated \texttt{speed} dataset. \textbf{(a)}~Qualitative summary showing three distinct fates at $t = 0.5$: direction ($m{=}1$) goes null, motion axis ($m{=}2$) remains intact, and speed degrades without vanishing. \textbf{(b)}~Quantitative trajectories of direction certainty, axis certainty, and per-clip speed error relative to probe baseline ($1.1\times \to 2.2\times \to 4.1\times$).}
\label{fig:ghost_state}
\end{figure}

\paragraph{The ``ghost state'': axis and speed survive while direction dies.}
To inspect what the off-manifold midpoint ($t = 0.5$) actually encodes, we probe it on the \texttt{speed} dataset, where direction and speed are decorrelated ($|r| = 0.001$) so all three probes are clean (\cref{fig:ghost_state}, \cref{tab:ghost_state}).
Rather than collapsing to random noise or zero speed (``left $+$ right $=$ stationary''), the midpoint enters a \emph{structured, unoccupied state} that no real training clip inhabits.
Direction ($m{=}1$) is annihilated (certainty $0.181$, $75.8^\circ$ error), yet \textbf{motion axis ($m{=}2$) survives intact} (certainty $0.914$, $5.9^\circ$ error mod~$180^\circ$).
Meanwhile, \textbf{speed is degraded but clearly retained} (population mean $2.136\;\mathrm{m/s}$, per-clip error $0.136\;\mathrm{m/s} = 2.2\times$ the $0.062$ baseline, still informative across the $0.25$--$4.0\;\mathrm{m/s}$ range).
This behavior aligns closely with the harmonic parity observed in \cref{sec:rep_ring}: opposite directions cancel in the $180^\circ$-antisymmetric $m{=}1$ subspace while reinforcing in the $180^\circ$-invariant $m{=}2$ axis subspace, leaving the model representing an object moving along a specific line at ${\sim}2.1\;\mathrm{m/s}$ with no direction of travel.
Note that this chord experiment probes near-opposite jumps ($\Delta\dir \approx 180^\circ$), where a straight line cuts deepest through the ring's empty center.
For smaller angular gaps $\Delta\dir$ (such as $45^\circ$, $90^\circ$, or $135^\circ$), the chord midpoint stays closer to the ring in proportion to $\cos(\Delta\dir / 2)$, reducing $m{=}1$ cancellation (while a $90^\circ$ gap is predicted to cancel the $m{=}2$ axis harmonic instead).

\begin{table}[t]
\centering
\caption{Multi-probe readout of the linear chord on \texttt{speed} clips ($|r(\dir, \spd)| = 0.001$; direction chance $90^\circ$, axis mod~$180^\circ$ chance $45^\circ$; speed probe baseline MAE $0.062\;\mathrm{m/s}$). At $t = 0.5$, the chord midpoint holds a structured, unoccupied ghost state.}
\label{tab:ghost_state}
\footnotesize
\setlength{\tabcolsep}{4pt}
\begin{tabular}{l c c c}
\toprule
Chord position & Direction ($m{=}1$) cert./err & \textbf{Axis ($m{=}2$) cert./err} & Speed mean / MAE (m/s) \\
\midrule
Unsteered ($t{=}0.0$) & $0.981$ / $3.2^\circ$ & $0.973$ / $3.7^\circ$ & $2.104$ / $0.071$ ($1.1\times$) \\
\textbf{Midpoint ($t{=}0.5$)} & $\mathbf{0.181}$ / $\mathbf{75.8^\circ}$ & $\mathbf{0.914}$ / $\mathbf{5.9^\circ}$ & $\mathbf{2.136}$ / $\mathbf{0.136}$ ($2.2\times$) \\
Endpoint ($t{=}1.0$) & $0.984$ / --- & $0.980$ / --- & $2.167$ / $0.258$ ($4.1\times$) \\
\bottomrule
\end{tabular}
\end{table}

\begin{figure}[t]
\centering
\includegraphics[width=0.98\linewidth]{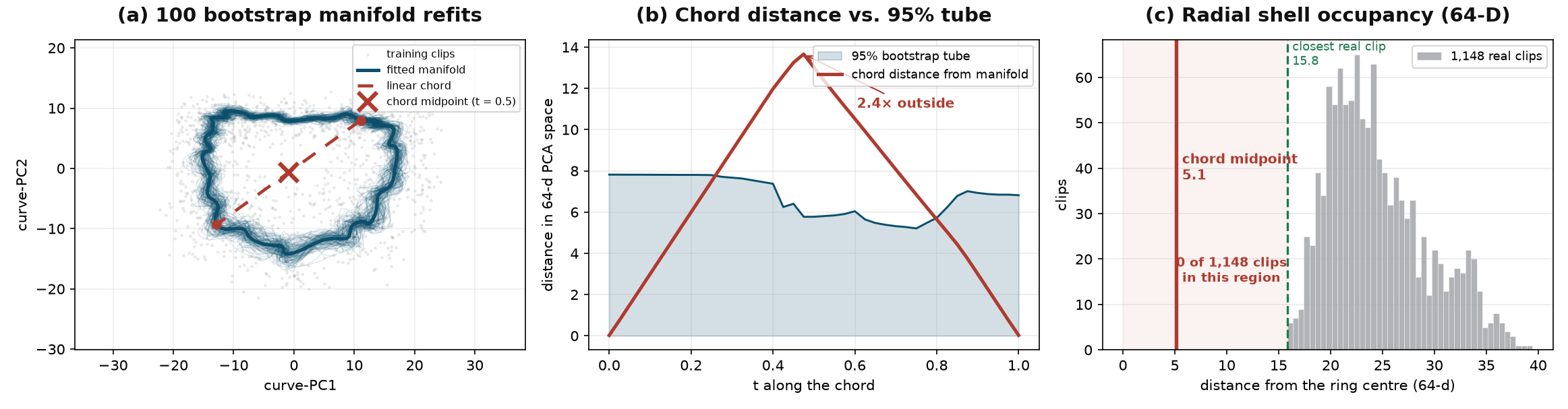}
\caption{Statistical occupancy test of the $t = 0.5$ off-manifold ghost state across $1{,}148$ training clips. \textbf{(a)}~$100$ full-pipeline bootstrap refits of the direction ring projected into a common reference basis, with a chord cutting across the interior. \textbf{(b)}~The chord leaves the $95\%$ bootstrap tube for $51\%$ of its length (up to $2.4\times$ outside). \textbf{(c)}~Radial-shell occupancy in $64$-D PCA space separates the two cleanly: $0$ of $1{,}148$ real clips lie closer to the ring center than the chord midpoint ($5.10$ vs.\ minimum real radius $15.81$, $z = -4.1$).}
\label{fig:bootstrap_tube}
\end{figure}

\paragraph{Radial-shell occupancy shows the interior is genuinely empty.}
To test whether the $t = 0.5$ midpoint merely lies within spline-fitting noise, we perform $100$ full-pipeline bootstrap refits (re-fitting PCA, centroids, and periodic spline on resampled training clips and projecting into a common reference basis; \cref{fig:bootstrap_tube}).
While the chord exits the $95\%$ bootstrap confidence tube for $51\%$ of its length (peaking at $2.4\times$ outside; \cref{fig:bootstrap_tube}(a,b)), naive \emph{distance from the centroid curve} fails as a diagnostic: $77\%$ of real training clips sit farther from the curve than the chord midpoint ($17.20$ mean vs.\ $13.01$) because high-dimensional nuisance scatter wraps around the curve.
A sharper diagnostic is \textbf{radial-shell occupancy} (\cref{fig:bootstrap_tube}(c)): in $64$-D PCA space, the $1{,}148$ real training clips occupy a hollow shell with distances from the ring center ranging from $15.81$ (minimum) to $39.44$ (median $23.69$).
The chord midpoint sits deep inside the hole at radius $5.10$ ($0.32\times$ the closest real clip, $z = -4.1$): \textbf{$0$ of $1{,}148$ real clips} lie closer to the center, and its nearest real neighbor lies at distance $16.06$ ($99.5$th percentile of clip-to-clip nearest-neighbor distances, median $10.41$).

\subsection{Mechanistic Diagnosis: Attention Rotates Multi-Probe Linear Edits Away}
\label{sec:steer_mechanism}
\begin{figure}[t]
\centering
\includegraphics[width=0.92\linewidth]{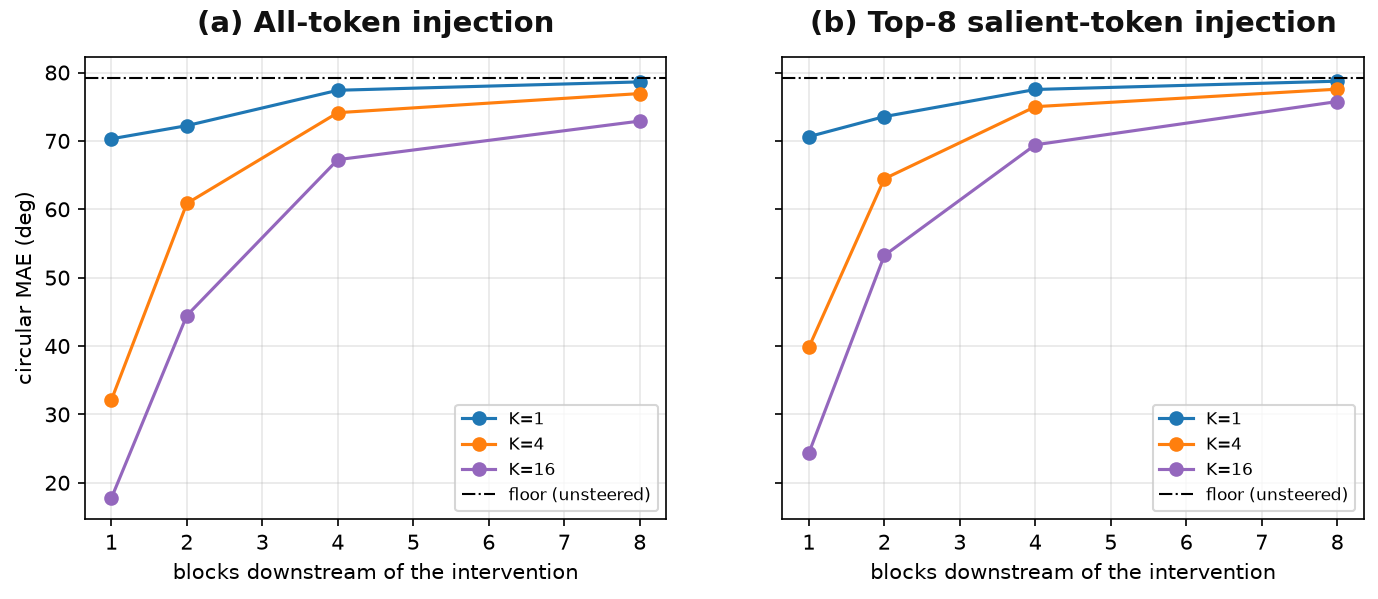}
\caption{Downstream propagation of a layer-$16$ multi-probe linear direction edit ($K \in \{1, 4, 16\}$) through the frozen encoder. \textbf{(a)}~Adding $\dxlin$ uniformly to all $2{,}048$ tokens is genuinely causal one block downstream ($17.7^\circ$ at $K{=}16$, $77\%$ retained) but decays to $15\%$ by four blocks and $9\%$ by eight blocks. \textbf{(b)}~Restricting injection to only the top-$8$ salient tokens propagates slightly worse ($24.3^\circ$ at $+1$ block), suggesting that background-token dilution is not the primary cause.}
\label{fig:causal_decay}
\end{figure}

We now return to the second question: what happens when a multi-probe linear edit ($K = 16$, layer~$16$) avoids the $t = 0.5$ ghost state by jumping directly to a \emph{valid} target direction?
Propagating that edit through the live residual stream reveals rapid decay (\cref{fig:causal_decay}(a)).
Measured by probes fitted on unmodified downstream activations, the $K = 16$ edit starts at $5.3^\circ$ in feature space, retains $77\%$ of its effect one block later at layer~$17$ ($17.7^\circ$ vs.\ $78.4^\circ$ floor), drops to $44\%$ at layer~$18$ ($44.5^\circ$), and falls to just $15\%$ after four blocks ($67.3^\circ$ at L20) and $9\%$ after eight blocks ($72.9^\circ$ at L24).
Restricting injection solely to the top-$8$ salient tokens per timestep (reducing perturbation energy by $32\times$ while preserving the exact pooled shift) propagates slightly \emph{worse} ($24.3^\circ$ vs.\ $17.7^\circ$ at L17; \cref{fig:causal_decay}(b)), suggesting that background-token smearing is not the main cause of decay.

To isolate \emph{why} the network undoes the edit, we instrument blocks~$16$--$20$ at half-block resolution (\texttt{in} $\to$ \texttt{attn} $\to$ \texttt{out}) with probes fitted per position on $600$ disjoint training clips (\cref{tab:mechanism}):
\begin{itemize}
    \item \textbf{LayerNorm rescaling is ruled out as the main cause:} Token norms and channel standard deviations remain within $0.5\%$ of $1.0$ relative to unmodified controls at every half-block ($0.9986$--$1.0027$), and only $0.60\%$ of the edit's energy lies along the all-ones vector removed by LayerNorm mean subtraction.
    \item \textbf{The edit is rotated, not erased:} Four blocks downstream (L20.out), \textbf{$69\%$ of the total perturbation norm survives} ($0.687$), yet readout error degrades from $9.1^\circ$ to $69.6^\circ$. The fraction aligned with the direction readout subspace drops from $0.316$ to $0.149$, meaning only \textbf{$32\%$ of the readout-aligned component survives} ($0.102$ vs.\ $0.316$). The readout-relevant component decays $2.2\times$ faster than the perturbation itself.
    \item \textbf{Attention accounts for $77\%$ of the decay:} Summing the readout error added by each sublayer across blocks~$16$--$20$, self-attention accounts for \textbf{$+46.3^\circ$ ($77\%$)}, concentrated sharply in blocks~$17$ ($+15.2^\circ$) and $18$ ($+26.2^\circ$), whereas the MLP contributes only $+14.2^\circ$ ($23\%$). This suggests that MLP attraction plays at most a secondary role ($23\%$ of added error) in this regime; instead, self-attention appears to be the dominant driver, mixing token-relative interactions and rotating a spatially uniform linear edit into directions the direction readout no longer tracks.
\end{itemize}

\begin{table}[t]
\centering
\caption{Half-block causal diagnosis of a layer-$16$ multi-probe linear edit ($K = 16$) across blocks~$16$--$20$. \textbf{Left:} Surviving perturbation norm $\norm{\Delta}$ (normalized to $1.0$ at injection), fraction aligned with the position's $2$-D direction readout subspace (random vector $= 0.044$), and LayerNorm token-norm ratio vs.\ control. \textbf{Right:} Readout error added per sublayer (attention causes $77\%$ of total decay).}
\label{tab:mechanism}
\footnotesize
\setlength{\tabcolsep}{4.5pt}
\begin{tabular}{l r r r r | c r r}
\toprule
Position & Steered & $\norm{\Delta}$ & Aligned frac. & LN ratio & Block & Attn $\Delta$err & MLP $\Delta$err \\
\midrule
L16.in (inject) & $9.1^\circ$  & $1.000$ & $0.316$ & $1.0012$ & 16 & $-2.5^\circ$ & $+2.5^\circ$ \\
L17.in          & $9.1^\circ$  & $0.881$ & $0.331$ & $1.0026$ & 17 & $\mathbf{+15.2^\circ}$ & $+2.7^\circ$ \\
L18.in          & $27.0^\circ$ & $0.783$ & $0.173$ & $1.0010$ & 18 & $\mathbf{+26.2^\circ}$ & $+4.1^\circ$ \\
L19.in          & $57.3^\circ$ & $0.704$ & $0.201$ & $0.9992$ & 19 & $+7.2^\circ$ & $+3.1^\circ$ \\
L20.out         & $69.6^\circ$ & $\mathbf{0.687}$ & $\mathbf{0.149}$ & $0.9986$ & 20 & $+0.2^\circ$ & $+1.9^\circ$ \\
\midrule
\multicolumn{5}{l|}{Retained after 4 blocks: $69\%$ norm vs.\ $32\%$ readout-aligned} & \textbf{Total} & $\mathbf{+46.3^\circ}$ \textbf{(77\%)} & $+14.2^\circ$ (23\%) \\
\bottomrule
\end{tabular}
\end{table}

This diagnosis sets up a direct test: if downstream attention discards ambient-space linear edits because they fight the encoder's geometry, does a single edit that respects the direction ring survive propagation, beat multi-layer linear clamping, and actually redirect \vjepa{}'s future forecast?
We turn to that test next.

\section{On-Manifold Control and World-Model Forecasting}
\label{sec:manifold_control}

Section~\ref{sec:steering_geometry} showed why linear edits fail on the closed direction ring: straight chords cross an unoccupied interior ghost state, while even valid-target multi-probe linear edits are rotated out of the readout subspace by downstream encoder attention.
We now evaluate single-layer on-manifold periodic-spline steering (using the $64$-D PCA centroid-spline method of \citet{wurgaft2026manifold}) at layer~$16$ under the exact same protocol ($16$-frame single-disk clips, strictly interior held-out target values, leak-free \poolsal{} pooling, and held-out probes fitted on unmodified activations), testing downstream propagation, continuous feature clamping, and \vjepa{}'s own latent predictor forecast.

\subsection{Static Endpoint Rankings Reverse Under Propagation}
\label{sec:control_reversal}
Note an important distinction from \cref{sec:steer_topology}: a single-step ($t = 1$) spline edit is identical to the endpoint of the linear chord, since both shift a clip's manifold component to the target value's spline-interpolated centroid while preserving its off-manifold residual (the periodic spline is still required to interpolate strictly held-out target angles).
Rather than comparing two intermediate paths, this section therefore compares two ways of choosing \emph{where} to move the activation at layer~$16$: the minimum-norm push that satisfies $K = 16$ linear probes versus a single displacement onto the target's on-manifold location on the ring.

\paragraph{At the edited layer, multi-probe linear steering wins.}
Measured statically in feature space at the intervention layer itself, multi-probe linear steering ($K = 16$) outperforms spline steering on all three variables: $5.32^\circ$ versus $7.02^\circ$ on direction (floor $83.9^\circ$, ceiling $4.62^\circ$), $0.103$ versus $0.224\;\mathrm{m/s}$ on speed (floor $1.074$, ceiling $0.121$), and $0.452$ versus $0.664\;\mathrm{m/s}^2$ on acceleration (floor $2.808$, ceiling $0.253$).
This static gap is stable across spline PCA dimensions $n_{\mathrm{pca}} \in \{8, \dots, 128\}$ ($8.2^\circ \to 7.0^\circ$ for direction) and is expected by construction: multi-probe linear steering explicitly solves for probe readouts, overshooting natural unit alignment ($+1.329$ vs.\ $+1.030$ for the spline), whereas the spline simply moves activations to the target value's centroid.

\begin{figure}[t]
\centering
\includegraphics[width=0.95\linewidth]{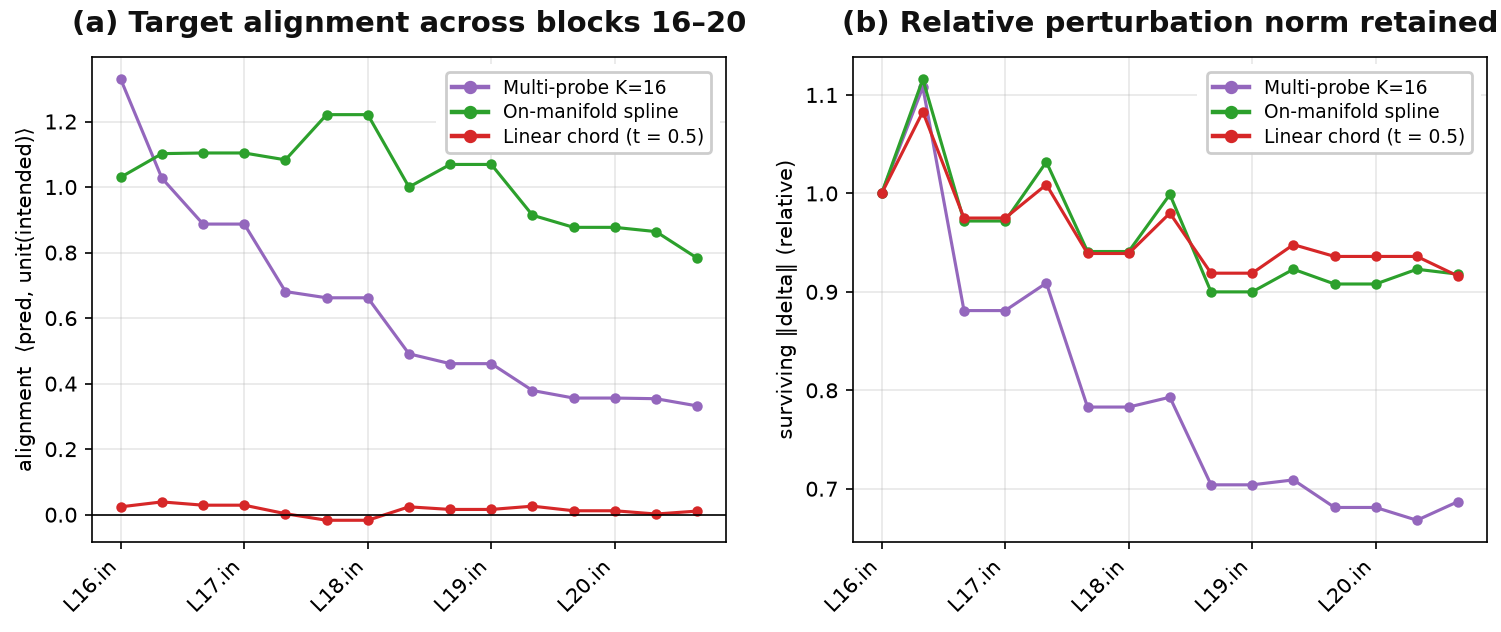}
\caption{Propagation of layer-$16$ direction edits through blocks~$16$--$20$. \textbf{(a)}~Target alignment: multi-probe $K{=}16$ overshoots at injection ($+1.33$) and decays to $25\%$ ($+0.33$), linear chord $t{=}0.5$ carries no directional information from injection ($+0.02$), while a single on-manifold spline starts at natural unit alignment ($+1.03$) and retains $76\%$ ($+0.78$). \textbf{(b)}~Relative perturbation norm retained: the spline retains $92\%$ of its norm versus $69\%$ for multi-probe.}
\label{fig:retention}
\end{figure}

\paragraph{Four blocks downstream, the ordering flips $3\times$ (and $3.6\times$ at matched norm).}
Injecting both edits at layer~$16$ and propagating through blocks~$16$--$20$ reverses the static verdict (\cref{fig:retention}, \cref{tab:retention_norm}).
Four blocks downstream, the single on-manifold spline edit retains \textbf{$76.0\%$} of its intended alignment ($+1.030 \to +0.783$; $92\%$ of perturbation norm retained), whereas multi-probe linear steering ($K = 16$) retains only \textbf{$25.0\%$} ($+1.329 \to +0.332$; $69\%$ of norm retained).
Tellingly, the spline edit places \emph{less} of its energy into the $2$-D direction readout subspace at injection ($0.092$ vs.\ $0.316$), yet produces a cleaner, more durable downstream shift, consistent with landing in a region of activation space that downstream computation better preserves.

Because the spline edit has a larger natural perturbation norm ($\norm{\Delta} = 22.1$ vs.\ $8.5$ for $K = 16$), we test whether survival is merely a magnitude effect by rescaling the multi-probe linear edit from $0.5\times$ to $2.6\times$ (matching $\norm{\Delta} = 22.1$; \cref{tab:retention_norm}).
Retention actually \emph{decreases} as the linear edit grows ($31.2\% \to 21.0\%$): the larger norm was a handicap rather than an advantage, widening the spline's retention lead to \textbf{$3.6\times$} ($76.0\%$ vs.\ $21.0\%$).
Even when handed $3\times$ higher initial alignment ($+3.261$ vs.\ $+1.030$) at the exact same perturbation norm, the rescaled linear edit finishes \emph{below} the spline four blocks later ($+0.686$ vs.\ $+0.783$).
Meanwhile, the linear chord midpoint ($t = 0.5$) retains $92\%$ of its norm (\cref{fig:retention}(b)) but starts at $+0.024$ alignment (\cref{fig:retention}(a)).
Together, these curves point to two distinct linear failure modes: multi-probe linear steering starts aligned and is rotated out by attention, whereas the chord midpoint lands in a semantically empty interior from the start.

\begin{table}[t]
\centering
\caption{Norm-matched propagation retention at four blocks downstream (L16 $\to$ L20) for direction edits. Rescaling the Euclidean multi-probe edit lowers its fractional retention ($31.2\% \to 21.0\%$); at matched norm ($\norm{\Delta} = 22.1$), the single spline edit retains $3.6\times$ more alignment and finishes higher despite starting at one-third the initial alignment.}
\label{tab:retention_norm}
\footnotesize
\setlength{\tabcolsep}{6pt}
\begin{tabular}{l r r r r}
\toprule
Layer-16 intervention & $\norm{\Delta}$ & Align.\ at inject & Align.\ at L20 (+4) & Retained \\
\midrule
Multi-probe $K{=}16$ ($\times 0.5$) & $4.2$  & $+0.725$ & $+0.226$ & $31.2\%$ \\
Multi-probe $K{=}16$ ($\times 1.0$) & $8.5$  & $+1.329$ & $+0.332$ & $25.0\%$ \\
Multi-probe $K{=}16$ ($\times 2.0$) & $17.0$ & $+2.537$ & $+0.552$ & $21.7\%$ \\
Multi-probe $K{=}16$ ($\times 2.6$, matched norm) & $22.1$ & $+3.261$ & $+0.686$ & $21.0\%$ \\
\midrule
\textbf{On-manifold spline (single edit)} & $\mathbf{22.1}$ & $\mathbf{+1.030}$ & $\mathbf{+0.783}$ & $\mathbf{76.0\%}$ \\
\bottomrule
\end{tabular}
\end{table}

\subsection{Continuous Feature Clamping vs.\ One-Shot Geometric Steering}
\label{sec:control_clamping}
\begin{figure}[t]
\centering
\includegraphics[width=0.98\linewidth]{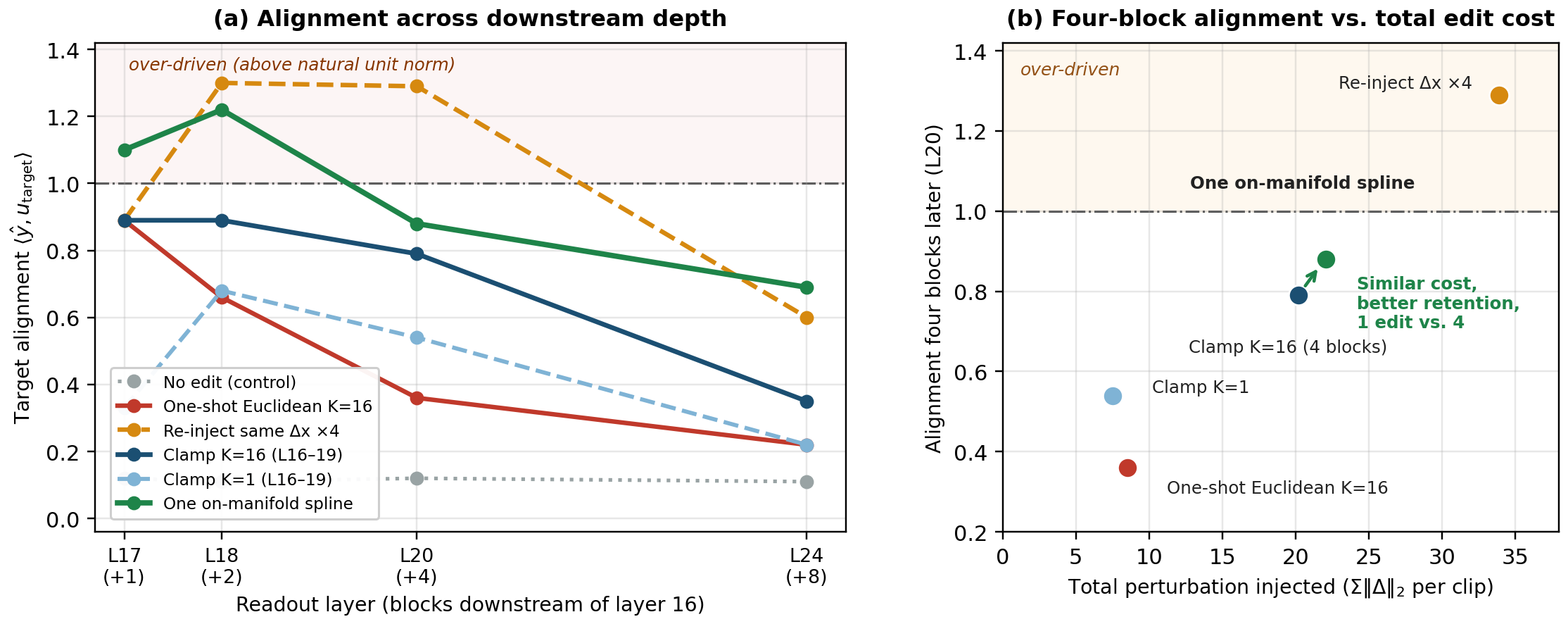}
\caption{Continuous feature clamping across blocks~$16$--$19$ versus one-shot steering on held-out direction clips and targets. \textbf{(a)}~Target alignment across downstream depth (L17--L24): clamping $K{=}16$ doubles four-block retention over one-shot Euclidean ($+0.79$ vs.\ $+0.36$), while naive re-injection over-drives alignment past unit norm ($+1.30$). \textbf{(b)}~Four-block alignment versus total injected perturbation $\Sigma\norm{\Delta}$: a single on-manifold spline edit beats four clamped linear edits at comparable perturbation cost ($+0.88$ vs.\ $+0.79$ at L20; $2\times$ stronger at L24).}
\label{fig:clamping}
\end{figure}

A natural response to attention rotation is to stop expecting a single linear edit to survive on its own and instead re-assert the target feature at every block, a technique known in LLM interpretability as \emph{continuous feature clamping}~\citep{templeton2024scaling}.
We test clamping in \vjepa{} across blocks~$16$--$19$, carefully separating two distinct operations (\cref{fig:clamping}, \cref{tab:clamping}):
(i)~\textbf{clamping}, which reads the per-layer probe at each block and applies only the minimum-norm correction needed to restore the target (self-limiting when drift is small), versus
(ii)~naive \textbf{re-injection}, which blindly adds the same $\Delta x$ four times.
To keep the comparison fair, clamping uses the same $K = 16$ subspace (clamping with $K = 1$ reaches only $+0.54$ at L20).

\begin{table}[t]
\centering
\caption{Target alignment across depth (L17--L24) and total perturbation cost ($\Sigma\norm{\Delta}$ per clip) for clamping, re-injection, and one-shot steering on held-out direction values.}
\label{tab:clamping}
\footnotesize
\setlength{\tabcolsep}{5pt}
\begin{tabular}{l r r r r r}
\toprule
Intervention arm & L17 (+1) & L18 (+2) & \textbf{L20 (+4)} & \textbf{L24 (+8)} & $\Sigma\norm{\Delta}$ \\
\midrule
No edit (control) & $+0.12$ & $+0.11$ & $+0.12$ & $+0.11$ & $0.0$ \\
One-shot Euclidean ($K{=}16$, L16) & $+0.89$ & $+0.66$ & $+0.36$ & $+0.22$ & $8.5$ \\
Re-inject same $\Delta x \times 4$ (L16--19) & $+0.89$ & $+1.30$ & $+1.29$ & $+0.60$ & $33.9$ \\
Clamp $K{=}1$ (L16--19) & $+0.33$ & $+0.68$ & $+0.54$ & $+0.22$ & $7.5$ \\
Clamp $K{=}16$ (L16--19) & $+0.89$ & $+0.89$ & $+0.79$ & $+0.35$ & $20.2$ \\
\midrule
\textbf{One on-manifold spline (L16)} & $\mathbf{+1.10}$ & $\mathbf{+1.22}$ & $\mathbf{+0.88}$ & $\mathbf{+0.69}$ & $\mathbf{22.1}$ \\
\bottomrule
\end{tabular}
\end{table}

Continuous feature clamping transfers cleanly to a video world model: clamping $K = 16$ across four blocks more than doubles L20 alignment over one-shot multi-probe linear steering ($+0.79$ vs.\ $+0.36$; \cref{fig:clamping}(a)), whereas naive re-injection over-drives activations past natural unit norm ($+1.30$) at $4\times$ the edit cost ($\Sigma\norm{\Delta} = 33.9$).
Comparing clamping against geometry highlights a sharp trade-off (\cref{fig:clamping}(b)): a \textbf{single on-manifold spline edit at layer~$16$} outperforms \textbf{four clamped linear edits} at essentially the same total perturbation budget ($\Sigma\norm{\Delta} = 22.1$ vs.\ $20.2$), achieving higher alignment at every readout depth ($+0.88$ vs.\ $+0.79$ at L20) and opening a \textbf{$2\times$ advantage by eight blocks downstream} ($+0.69$ vs.\ $+0.35$ at L24).
Rather than repeatedly overriding downstream decay with layer-by-layer linear clamps, a single on-manifold edit is largely preserved by downstream computation without repeated intervention.

\subsection{Steering the World Model's Own Latent Forecast}
\label{sec:control_forecast}
\begin{figure}[t]
\centering
\includegraphics[width=0.98\linewidth]{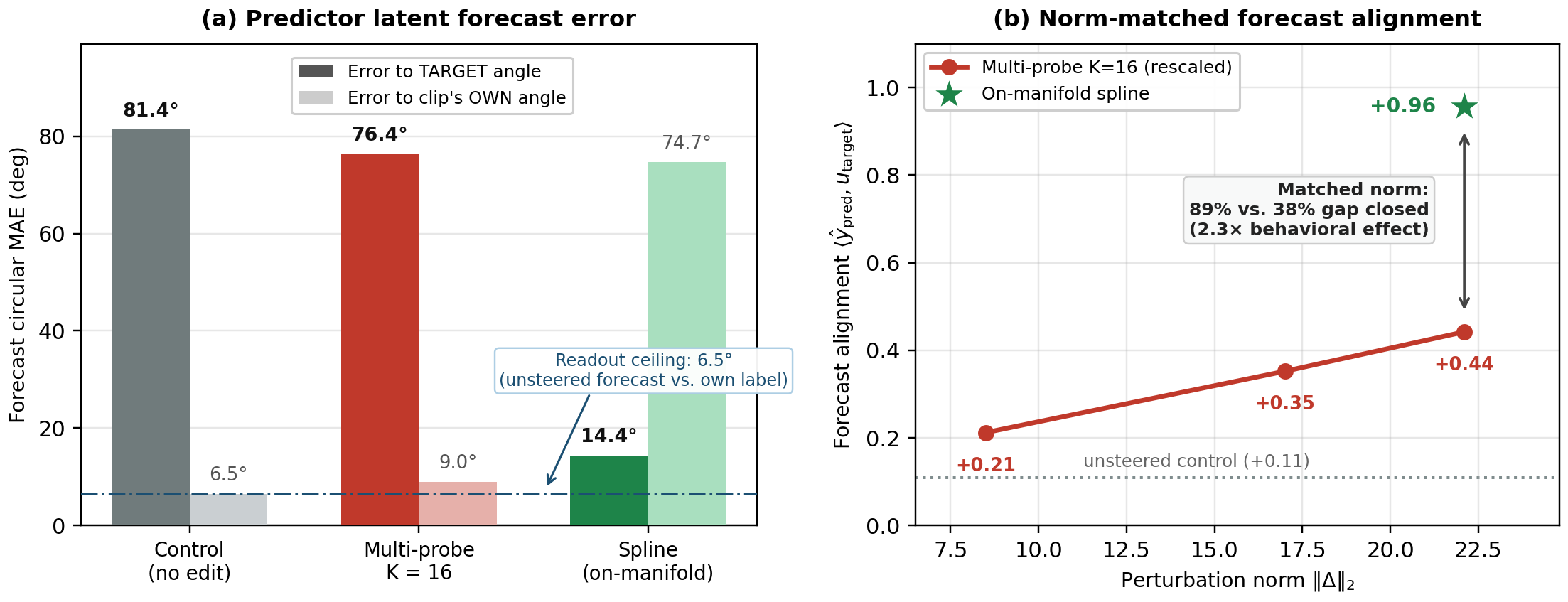}
\caption{Steering \vjepa{}'s shipped $12$-layer latent predictor (forecasting temporal blocks $4$--$7$ from $0$--$3$ after an encoder layer-$16$ edit). \textbf{(a)}~Forecast circular MAE against target versus original angle: multi-probe $K{=}16$ leaves the forecast predicting the original motion ($76.4^\circ$ vs.\ target, $9.0^\circ$ vs.\ own), whereas a single on-manifold spline redirects it onto the target ($14.4^\circ$ vs.\ target, $74.7^\circ$ vs.\ own; $89.4\%$ of floor-to-ceiling gap closed). \textbf{(b)}~Norm-matched control: even rescaled $\times 2.61$ to match $\norm{\Delta} = 22.1$, multi-probe reaches only $+0.44$ alignment ($38.1\%$ gap closed) versus $+0.96$ ($89.4\%$) for the spline.}
\label{fig:behaviour_forecast}
\end{figure}

All results so far still read downstream \emph{encoder} probes.
To test whether representation geometry actually governs \emph{world-model behavior} in the sense of \citet{wurgaft2026manifold}, we next drive \vjepa{}'s shipped $12$-layer latent predictor.
We inject each edit at encoder layer~$16$, propagate through the remaining encoder blocks to layer~$24$, feed temporal blocks $0$--$3$ as context into the predictor to forecast masked temporal blocks $4$--$7$ in encoder latent space, and read the resulting forecast with a leak-free \poolsal{} probe trained exclusively on \emph{unsteered} forecasts.
On the same held-out-value test clips, the unsteered control reads each clip's \emph{own} direction at $6.5^\circ$ circular MAE (the readout ceiling) and reads a random held-out target at $81.4^\circ$ (the floor), defining a $74.9^\circ$ floor-to-ceiling gap (\cref{fig:behaviour_forecast}, \cref{tab:behaviour_forecast}).

\begin{table}[t]
\centering
\caption{Predictor latent forecast steering across five arms (edit at encoder L16; forecast blocks $4$--$7$ read by an unsteered \poolsal{} probe on held-out-value test clips). Floor $= 81.4^\circ$, ceiling $= 6.5^\circ$ (same test clips vs.\ own label).}
\label{tab:behaviour_forecast}
\footnotesize
\setlength{\tabcolsep}{3.8pt}
\begin{tabular}{l r r r r r}
\toprule
Intervention arm & $\norm{\Delta}$ & MAE $\to$ target & MAE $\to$ own & Align.\ $\to$ target & Gap closed \\
\midrule
Control (no edit) & $0.0$  & $81.4^\circ$ & $\mathbf{6.5^\circ}$ & $+0.109$ & --- \\
Multi-probe $K{=}16$ ($\times 1.00$) & $8.5$  & $76.4^\circ$ & $9.0^\circ$  & $+0.212$ & $6.6\%$ \\
Multi-probe $K{=}16$ ($\times 2.00$) & $17.0$ & $65.4^\circ$ & $20.6^\circ$ & $+0.352$ & $21.4\%$ \\
Multi-probe $K{=}16$ ($\times 2.61$, matched norm) & $22.1$ & $52.9^\circ$ & $33.8^\circ$ & $+0.442$ & $38.1\%$ \\
\midrule
\textbf{On-manifold spline (single edit)} & $\mathbf{22.1}$ & $\mathbf{14.4^\circ}$ & $74.7^\circ$ & $\mathbf{+0.957}$ & $\mathbf{89.4\%}$ \\
\bottomrule
\end{tabular}
\end{table}

The contrast between linear and geometric control is stark (\cref{fig:behaviour_forecast}, \cref{tab:behaviour_forecast}):
\begin{itemize}
    \item \textbf{Multi-probe linear steering barely moves the forecast:} Standard $K = 16$ steering closes only \textbf{$6.6\%$} of the floor-to-ceiling gap ($81.4^\circ \to 76.4^\circ$); the predictor continues forecasting the clip's \emph{original} trajectory ($9.0^\circ$ vs.\ own angle; alignment to own $+0.830$).
    \item \textbf{On-manifold spline steering redirects the forecast onto the target:} A single layer-$16$ spline edit drives forecast error down to \textbf{$14.4^\circ$}, closing \textbf{$89.4\%$} of the gap (target alignment $+0.957$, own-angle alignment dropping to $+0.188$, certainty rising to $0.999$).
    \item \textbf{Not solely a magnitude effect (\cref{fig:behaviour_forecast}(b)):} Unlike encoder retention (\cref{tab:retention_norm}), scaling the multi-probe linear edit does help the forecast ($6.6\% \to 21.4\% \to 38.1\%$), but at \textbf{matched perturbation norm} ($\norm{\Delta} = 22.1$) it still reaches only $38.1\%$ ($52.9^\circ$) versus the spline's $89.4\%$ ($14.4^\circ$), a \textbf{$2.3\times$} behavioral advantage for targeting the manifold.
\end{itemize}

This result closes the loop on our central thesis within this controlled testbed: multi-probe linear steering satisfies every probe at layer~$16$ while leaving the world model's future prediction almost unchanged, whereas respecting the ring's geometry redirects the model's latent forecast.
We emphasize that ``behavior'' here is the predictor's \emph{latent} forecast read via probe rather than decoded video pixels; extending this link to pixel-space rollouts and multi-object scenes remains important future work (\cref{sec:discussion}).

\section{Discussion, Limitations, and Conclusion}
\label{sec:discussion}

\subsection{Broader Implications}
\label{sec:disc_implications}

\paragraph{Satisfying a probe is not steering a world model.}
A central practical lesson from our study is that static, single-layer probe evaluations can reverse once an intervention propagates through downstream computation.
At layer~$16$, multi-probe linear steering satisfies every held-out linear probe and outperforms periodic-spline steering statically; yet after passing through downstream encoder attention and \vjepa{}'s latent predictor, that same linear edit leaves the future forecast almost unchanged ($6.6\%$ gap closed vs.\ $89.4\%$ for the spline, and $38.1\%$ even at matched edit norm).
Any interpretability evaluation that stops at the edited layer mistakes local probe satisfaction for causal control of model behavior.

\paragraph{Topology as a diagnostic before choosing a steering method.}
Our results extend the geometric steering framework of \citet{wurgaft2026manifold} (see also \citet{engels2025not,raval2026curveball}) by separating topological from purely geometric effects.
Because straight-line edits stray far off-manifold for all three physical variables yet fail only for direction in our tests, our results point to global topology, rather than local curvature alone, as a key driver: open curves have valid neighboring states near straight chords, whereas closed rings enclose an unoccupied center.
This suggests a lightweight two-step diagnostic for steering in both video world models and language models~\citep{turner2023activation,templeton2024scaling,rimsky2024steering}: first, check whether class centroids close into a loop with an empty interior, which warns that straight-line interpolation will cut through unoccupied ghost states; second, when targeting a specific state, prefer displacing activations directly onto the target's on-manifold centroid (interpolated via spline) rather than taking a probe-only minimum-norm push.
On \vjepa{}'s direction ring, this single on-manifold placement outperforms four layers of continuous linear clamping at the same perturbation budget. One likely explanation is that landing on the data manifold avoids the downstream self-attention rotation seen for linear edits, though running the same half-block sublayer breakdown on spline edits remains open.

\paragraph{Methodological hygiene for video world-model interpretability.}
Three methodological pitfalls we controlled for in this study are likely to recur across video interpretability work.
First, object-centric pooling masks derived from ground-truth trajectories (\poolobj{}) leak the target label directly into the pooled feature: a tracker-only oracle using disk trajectories with \emph{no encoder activations at all} achieves $1.19^\circ$ circular MAE on direction ($0.011\;\mathrm{m/s}$ on speed, $0.036\;\mathrm{m/s}^2$ on acceleration), beating every encoder probe (\cref{tab:pooling_oracle}).
Unsupervised salience pooling (\poolsal{}) alongside uniform spatial averaging (\pooltmean{}) is therefore essential for measuring what the encoder actually computes.
Second, circular variables require non-degenerate evaluation metrics: reporting vector alignment and readout certainty alongside circular MAE prevents collapsed zero-norm predictions from looking artificially accurate near $\mathrm{atan2}(0,0)$.
Third, iterative erasure studies must compare readout rounds alongside subspace dimensionality so that higher-rank readouts (such as $2$-D $(\sin\dir, \cos\dir)$) are not mistaken for higher feature redundancy.

\subsection{Limitations}
\label{sec:disc_limitations}
As stated in Section~\ref{sec:intro}, our experiments are intentionally designed as a clean, controlled testbed to isolate fundamental geometric mechanisms.
Five explicit limitations bound how far our quantitative findings should be extrapolated:
\begin{enumerate}
    \item \textbf{Simplified single-object synthetic scenes.} All primary measurements use a single high-contrast circular disk translating on a uniform black background. Real-world video contains cluttered backgrounds, multiple interacting objects, occlusions, lighting changes, and camera ego-motion. Concurrent work~\citep{bouwens2026causal} provides encouraging external evidence that early-layer direction encoding and distributed subspace redundancy persist in cluttered synthetic scenes, real Kinetics video, and larger \vjepa{} ViT-H encoders; nevertheless, peak layer depths, harmonic spectra, and geometric steering margins will likely shift in naturalistic multi-object scenes.
    \item \textbf{Mutually exclusive speed and acceleration regimes.} In our primary datasets, speed clips have zero acceleration and acceleration clips start from zero initial velocity. Consequently, the speed $\leftrightarrow$ acceleration off-diagonal cells of the cross-variable leakage analysis could not be measured directly on the primary clips.
    \item \textbf{Low-speed pixel quantization floor.} At the lowest motion magnitudes ($< 0.5\;\mathrm{m/s}$), per-frame displacement falls to $0.00$--$0.02\;\mathrm{px}$ on the discrete $256 \times 256$ grid, causing relative speed error to rise $\sim 9\times$ at the bottom of the range ($17.6\%$ relative MAE at $0.40\;\mathrm{m/s}$ vs.\ $2.0\%$ at $3.82\;\mathrm{m/s}$). This reflects a stimulus-level resolution limit rather than an encoder failure.
    \item \textbf{Temporal horizon mismatch ($16$ vs.\ $64$ frames).} The evaluated \vjepa{} checkpoint (\texttt{fpc64}) was pretrained on $64$-frame clips, whereas all our experiments feed $16$-frame clips. Longer temporal windows may strengthen acceleration encoding and improve low-speed resolution.
    \item \textbf{Latent-space forecast and propagation horizon.} Our behavioral evaluation (Section~\ref{sec:control_forecast}) reads \vjepa{}'s predictor output in encoder latent space via an unsteered probe rather than decoding future frames into pixels. Because \vjepa{} is a non-generative latent-prediction architecture~\citep{lecun2022path,assran2025vjepa2}, closing the remaining step from steered latent forecasts to rendered video rollouts or downstream physical control policies remains untested. In addition, downstream propagation is tracked up to $8$ blocks (L16 $\to$ L24) for direction and $2$ blocks for open-manifold scalar controls.
\end{enumerate}

\subsection{Future Work}
\label{sec:disc_future}
The limitations above point directly to a focused set of ablations and extensions:
\begin{itemize}
    \item \textbf{Controlled visual and kinematic ablations:} Evaluating joint speed-and-acceleration clips (to complete the $3 \times 3$ cross-variable leakage matrix), $64$-frame (\texttt{fpc64}) clips, antialiased sub-pixel rendering, textured or noisy backgrounds, and multi-object scenes with occlusion.
    \item \textbf{Cross-regime direction transfer:} Because all three datasets span the same $64$ travel angles under different motion regimes (mixed velocity/acceleration, constant speed, and acceleration from rest), testing direction probes and splines trained on one dataset directly on the others will measure how invariant the closed direction ring is across kinematic regimes.
    \item \textbf{From latent forecasts to embodied behavior:} Pairing on-manifold latent steering with a visual decoder or downstream planning and robotics control heads~\citep{assran2025vjepa2} to test whether geometric steering translates directly into altered physical actions and rendered trajectories.
\end{itemize}

\subsection{Conclusion}
\label{sec:disc_conclusion}
We investigated how a frozen \vjepa{} world-model encoder represents planar direction, speed, and acceleration, and how representation geometry governs causal control in a controlled single-object video setting.
All three kinematic variables are linearly decodable with roughly equal redundancy ($\sim 67$--$71$ independent readouts), but they separate sharply by depth and topology: speed and acceleration peak early along open curves, whereas direction peaks deeper as a closed, multi-harmonic $S^1$ ring with an empty interior.
That topological structure offers a direct account of why straight-line interpolation fails specifically on direction in our experiments: chords across the closed ring cut through unoccupied ghost states that retain motion axis and degraded speed while erasing directional sense, whereas open-manifold scalars incur no penalty.
Independently, even valid-target multi-probe linear edits land off the manifold and are rotated out of the readout subspace by downstream self-attention.
Replacing those probe-only steps with a single layer-$16$ displacement onto the target's periodic-spline location on the ring reverses this decay: it retains $3.6\times$ more downstream alignment at matched norm, outperforms four layers of continuous linear clamping at similar total perturbation cost, and redirects \vjepa{}'s own latent predictor forecast ($89.4\%$ of the gap closed versus $6.6\%$ for multi-probe linear steering).
Within this controlled testbed, our findings suggest that representation topology and manifold geometry, rather than local linear decodability alone, play a central role in whether an activation intervention steers a world model.

\bibliographystyle{plainnat}
\bibliography{references}

\clearpage
\appendix

\section{Extended Representation and Geometry Diagnostics}
\label{app:extended}

\subsection{Open-Manifold Scalar Centroid Geometry}
\label{app:scalar_manifolds}
\begin{figure}[t]
\centering
\includegraphics[width=0.98\linewidth]{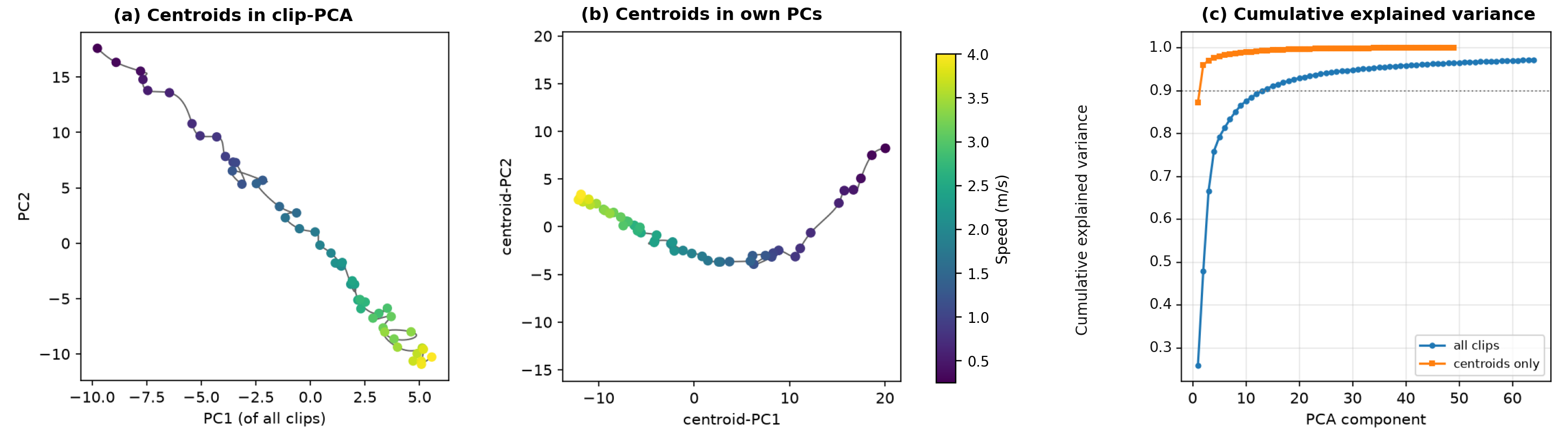}
\caption{Speed centroid geometry at layer~$14$ (\poolsal{} pooling). \textbf{(a)}~Per-value centroids projected into the top two clip-level PCs trace an open curve. \textbf{(b)}~Centroids in their own principal components form a smooth, monotonic open arc from $0.25$ to $4.0\;\mathrm{m/s}$. \textbf{(c)}~Cumulative explained variance for all clips versus per-value centroids.}
\label{fig:app_manifold_speed}
\end{figure}

\begin{figure}[t]
\centering
\includegraphics[width=0.98\linewidth]{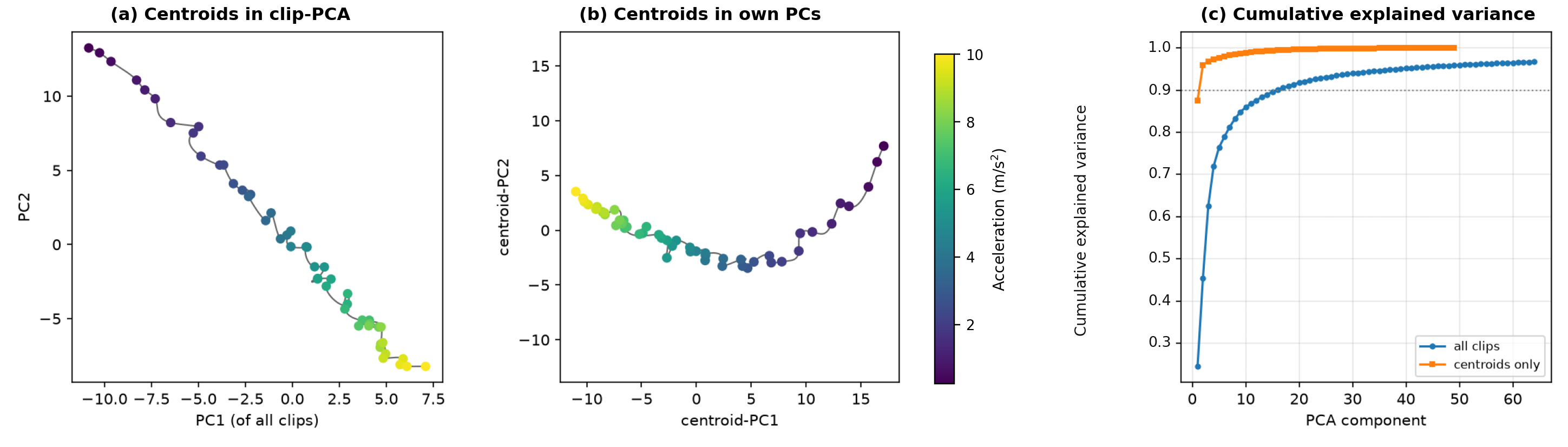}
\caption{Acceleration centroid geometry at layer~$14$ (\poolsal{} pooling). \textbf{(a)}~Per-value centroids in clip-level PCs. \textbf{(b)}~Centroids in their own principal components form a smooth, monotonic open arc from $0.25$ to $10.0\;\mathrm{m/s}^2$, mirroring speed. \textbf{(c)}~Cumulative explained variance for all clips versus per-value centroids.}
\label{fig:app_manifold_acceleration}
\end{figure}

To contrast directly with the closed direction ring shown in \cref{fig:manifold_dir}, \cref{fig:app_manifold_speed} and \cref{fig:app_manifold_acceleration} show the per-value centroid geometry for speed (layer~$14$) and acceleration (layer~$14$) under leak-free \poolsal{} pooling.
Unlike direction, both scalar variables trace smooth, monotonic \emph{open} curves in both raw clip-PCA space (\textbf{a}) and their own centroid principal components (\textbf{b}), with over $95\%$ of centroid variance captured within the first two to three components (\textbf{c}).
Because neither curve closes into a loop with an unoccupied interior, straight-line chords between distinct speed or acceleration values remain near valid regions of activation space, consistent with the absence of an open-manifold behavioral penalty in \cref{sec:steer_topology}.

\subsection{Stratified Speed Precision and Sub-Pixel Resolution}
\label{app:decile_speed}
\begin{figure}[t]
\centering
\includegraphics[width=0.94\linewidth]{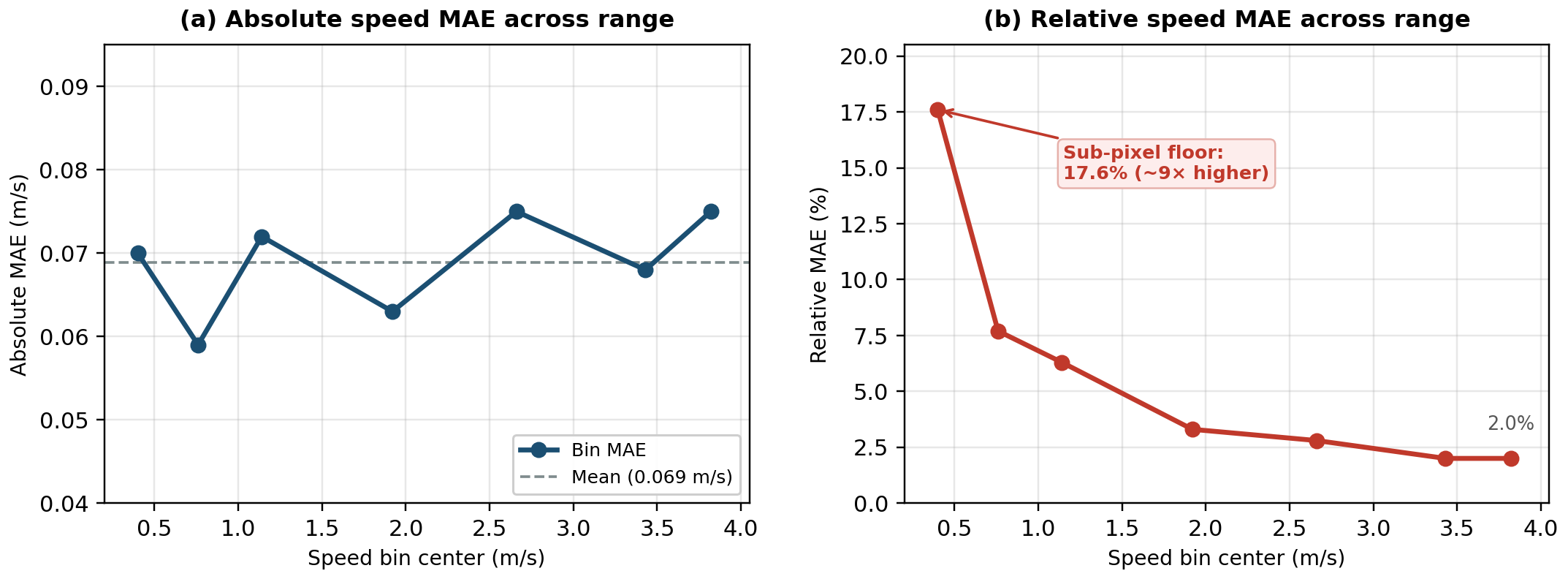}
\caption{Stratified speed probing precision across the velocity range (layer~$16$, \poolsal{} pooling, held-out \texttt{clip} axis). \textbf{(a)}~Absolute MAE remains roughly constant ($0.059$--$0.075\;\mathrm{m/s}$). \textbf{(b)}~Relative MAE increases $\sim 9\times$ at the lowest speed bin ($17.6\%$ at $0.40\;\mathrm{m/s}$ vs.\ $2.0\%$ at $3.82\;\mathrm{m/s}$) due to sub-pixel frame-to-frame motion quantization.}
\label{fig:app_decile_speed}
\end{figure}

Because the held-out \texttt{value} split reserves $15$ interior values, fine-grained bin stratification across the full speed range uses the held-out \texttt{clip} split ($384$ test clips spanning all $64$ discrete speeds) at layer~$16$ under \poolsal{} pooling (\cref{fig:app_decile_speed}, \cref{tab:app_decile_speed}).
Absolute prediction error stays nearly flat across the entire range ($0.059$--$0.075\;\mathrm{m/s}$; mean $0.069\;\mathrm{m/s}$), indicating roughly constant absolute precision.
Consequently, \emph{relative} MAE rises sharply by $\sim 9\times$ at the bottom of the speed range ($17.6\%$ at $0.40\;\mathrm{m/s}$ vs.\ $2.0\%$ at $3.82\;\mathrm{m/s}$), matching the pixel-quantization scale of the $256 \times 256$ stimulus grid ($\sim 20\;\mathrm{px}$ total displacement per $\mathrm{m/s}$, yielding $0.00$--$0.02\;\mathrm{px}$ per-frame displacement at the lowest speeds).

\begin{table}[t]
\centering
\caption{Stratified speed MAE and relative error across speed bins (layer~$16$, \poolsal{} pooling, held-out \texttt{clip} split).}
\label{tab:app_decile_speed}
\footnotesize
\setlength{\tabcolsep}{7pt}
\begin{tabular}{l r r r r r r r}
\toprule
Speed bin center ($\mathrm{m/s}$) & $0.40$ & $0.76$ & $1.14$ & $1.92$ & $2.66$ & $3.43$ & $3.82$ \\
\midrule
Absolute MAE ($\mathrm{m/s}$) & $0.070$ & $0.059$ & $0.072$ & $0.063$ & $0.075$ & $0.068$ & $0.075$ \\
Relative MAE ($\%$) & $\mathbf{17.6\%}$ & $7.7\%$ & $6.3\%$ & $3.3\%$ & $2.8\%$ & $2.0\%$ & $2.0\%$ \\
\bottomrule
\end{tabular}
\end{table}

\subsection{Reduced-Space PCA INLP Controls}
\label{app:pca_inlp}
To verify that the high representational redundancy and rank-$2$ readout scaling observed in full $1024$-D activation space (\cref{sec:rep_inlp}) are not artifacts of ambient high dimensionality, \cref{tab:app_pca_inlp} reports iterative nullspace projection inside PCA-reduced subspaces ($\text{PCA-}32$, $\text{PCA-}64$, and $\text{PCA-}128$), with each PCA basis fitted strictly on training rows to prevent held-out-value leakage.
Across every subspace dimension, direction spends roughly $1.6$--$2.1\times$ as many dimensions per threshold as speed and acceleration due to its rank-$2$ $(\sin\dir, \cos\dir)$ readout, confirming consistent readout-round redundancy across scales.
Note that near exhaustion in small subspaces (e.g., removing $126$ of $128$ random dimensions drops the random control to $R^2 = 0.363$), random removal becomes uninformative once the removed span approaches the ambient dimension; accordingly, the full $1024$-D run (\cref{tab:inlp}) serves as our headline control.

\begin{table}[t]
\centering
\caption{Iterative nullspace projection inside training-only PCA subspaces versus full $1024$-D activation space (\poolsal{} pooling). Entries report dimensions removed to reach $50\%$ / $10\%$ of initial $R^2$.}
\label{tab:app_pca_inlp}
\footnotesize
\setlength{\tabcolsep}{8pt}
\begin{tabular}{l c c c}
\toprule
Ambient subspace & Direction ($50\%$ / $10\%$) & Speed ($50\%$ / $10\%$) & Acceleration ($50\%$ / $10\%$) \\
\midrule
PCA-$32$ & $8$ / $16$ & $5$ / $7$ & $4$ / $6$ \\
PCA-$64$ & $12$ / $28$ & $8$ / $12$ & $7$ / $11$ \\
PCA-$128$ & $22$ / $50$ & $13$ / $20$ & $11$ / $18$ \\
Full $1024$-D (headline) & $142$ / $266$ & $69$ / $114$ & $67$ / $103$ \\
\bottomrule
\end{tabular}
\end{table}

\section{Reproducibility and Implementation Details}
\label{app:repro}

\cref{tab:app_repro} summarizes the model configuration, preprocessing, probing, and intervention hyperparameters used throughout the study.

\begin{table}[t]
\centering
\caption{Model, feature extraction, probing, and steering hyperparameters.}
\label{tab:app_repro}
\footnotesize
\setlength{\tabcolsep}{5pt}
\begin{tabular}{p{0.27\linewidth} p{0.68\linewidth}}
\toprule
Component & Configuration \\
\midrule
Checkpoint & Frozen \texttt{facebook/vjepa2-vitl-fpc64-256}: $24$-layer ViT-L/16 ($d = 1024$, $326\mathrm{M}$ params) plus shipped $12$-layer latent predictor ($d = 384$). \\
Input \& tokenization & $16$ frames at native $256 \times 256$ (bypassing $292 \to 256$ center crop to preserve full field of view); ImageNet normalization ($\mu = (0.485, 0.456, 0.406)$, $\sigma = (0.229, 0.224, 0.225)$); tubelet size $2$, patch size $16 \implies 8 \times 16 \times 16 = 2{,}048$ tokens ordered as $t \cdot 256 + h \cdot 16 + w$. \\
Residual-stream states & $26$ states per clip: indices $0$--$24$ are pre-final-LayerNorm block boundaries (\texttt{hidden\_states[0..24]}), and index $25$ is post-final-LayerNorm (\texttt{last\_hidden\_state}). \\
Spatial \& temporal pooling & Per-timestep spatial pooling over $256$ patches followed by mean over $8$ temporal tokens: \poolsal{} (top-$8$ patches by $\ell_2$ deviation from per-timestep spatial mean), \pooltmean{} (uniform spatial mean), and \poolobj{} (tracker-masked oracle reference only). \\
Data splits & Three axes per dataset: \texttt{value} ($15/64$ interleaved strictly interior values held out; headline interpolation protocol), \texttt{clip} ($25\%$ clips per value held out; nuisance generalization and deciles), and \texttt{extrap} (top $15\%$ values held out). \\
Linear ridge probes & Feature-standardized closed-form ridge regression; $8$ log-spaced values $\alpha \in \{10^{-3}, 10^{-2}, \dots, 10^{4}\}$ selected by validation MSE; targets $(\sin\dir, \cos\dir)$ for direction and raw scalars for speed/acceleration. \\
INLP implementation & Iteratively fits ridge probes, zeros exhausted features ($\sigma_j \le 10^{-3}\max_k \sigma_k$), deflates new readouts against the cumulative orthonormal basis, and projects out the span across all splits; matched against a fixed-seed random-subspace control. \\
Multi-probe steering & Minimum-norm Moore--Penrose solve $\Delta x = W^+ (y_{\mathrm{target}} - (Wx + b))$ over $K$ probes trained on disjoint training folds (retaining exact standardization intercepts $b = y_{\mathrm{mean}} - \mu^\top W_{\mathrm{raw}}$), verified to satisfy basis-probe targets within $10^{-6}$ and evaluated on a disjoint held-out probe. \\
Manifold spline steering & Follows \citet{wurgaft2026manifold}: training-only $64$-D PCA projection followed by cubic spline interpolation through per-value centroids (\texttt{bc\_type="periodic"} closing $[0^\circ, 360^\circ)$ for direction; \texttt{bc\_type="natural"} for speed and acceleration), preserving orthogonal residuals with $2{,}000$-point grid projection $s^{-1}$ for path interpolation. \\
Predictor forecast test & Layer-$16$ intervention propagated through encoder blocks $16$--$24$; temporal blocks $0$--$3$ passed as context to the shipped $12$-layer predictor to forecast masked blocks $4$--$7$ in encoder latent space; evaluated by a \poolsal{} probe trained exclusively on unsteered forecasts. \\
Precision \& caching & Full \texttt{float32} forward-pass extraction (batch size $4$) across all $4{,}572$ clips, cached once in \texttt{float16} ($\sim 5.4\;\mathrm{GB}$ immutable feature cache) so all probes, nullspace projections, and steering analyses operate on identical representations; cross-backend \texttt{float32} agreement $\ge 0.9999998$ mean-pooled cosine similarity across all layers. \\
\bottomrule
\end{tabular}
\end{table}

\end{document}